\documentclass{article}

\usepackage{PRIMEarxiv}
\usepackage[authoryear]{natbib}
\usepackage[utf8]{inputenc} 
\usepackage[T1]{fontenc}    
\usepackage{hyperref}       
\usepackage{url}            
\usepackage{booktabs}       
\usepackage{amsfonts}       
\usepackage{nicefrac}       
\usepackage{microtype}      
\usepackage{lipsum}
\usepackage{fancyhdr}       
\usepackage{graphicx}       
\graphicspath{{media/}}     
\usepackage{graphicx} 
\usepackage{float}
\usepackage{algorithm}  
\usepackage{algpseudocode}
\usepackage{color}
\usepackage{setspace}
\usepackage{amsmath}

\title{Approximate Bayesian inversion of geophysical data using flow maps
\thanks{Preprint submitted to Computers \& Geosciences} 
}

\author{
    Lin Zhou \\
  School of Info. \& Commun. Eng. \\
  Xi’an Jiaotong University \\
  Xi’an, China \\
  \hspace{-0.5em}\textit{and} \\
  Institute of Earth Sciences \\
  University of Lausanne \\
  Lausanne, Switzerland \\
  \texttt{lin.zhou@unil.ch} \\
   \And
  Roberto Miele \\
  Institute of Earth Sciences \\
  University of Lausanne \\
  Lausanne, Switzerland\\
  \texttt{roberto.miele@unil.ch} \\
   \And
  Zhaoqi Gao \\
  School of Info. \& Commun. Eng.  \\
  Xi’an Jiaotong University \\
  Xi’an, China\\
   \And
  Jinghuai Gao \\
  School of Info. \& Commun. Eng.  \\
  Xi’an Jiaotong University \\
  Xi’an, China\\
   \And
  Niklas Linde \\
  Institute of Earth Sciences \\
  University of Lausanne \\
  Lausanne, Switzerland\\
  \texttt{niklas.linde@unil.ch} \\
}

\begin{document}
\maketitle

\begin{abstract}
Probabilistic geophysical inversion using deep generative models that sample from a learned prior probability density function (pdf) has been investigated extensively. Diffusion models are state-of-the-art generative models that progressively denoise a noise vector. Recently, Corrected Diffusion Posterior Sampling (CDPS) was introduced to achieve fast and approximate Bayesian posterior sampling. Here, we adapt and evaluate CDPS to the flow map setting. Flow maps learn the transport between arbitrary generative times, enabling both successive sampling updates for detailed generative modeling and one-step predictions from any time $t$ to the final sample at $t=1$. The former offers the potential to reduce the number of generative time steps, while the latter provides an alternative to the denoiser-based predictions used in the original CDPS method.
For multi-Gaussian target distributions, analytical solutions are available for unconditional and conditional flow velocities with linear conditioning with Gaussian observation noise. These provide the benchmarks for evaluating the accuracy of the learned flow and the performance of the conditional sampling. We consider probabilistic inference of geostatistical acoustic impedance fields conditioned on sparse well-log or full-stack seismic observations. For linear conditioning on well data, the sampled posterior mean field agrees closely with the analytical mean, while the posterior standard deviations are slightly inflated. For nonlinear seismic inversion, the method produces realizations whose synthetic seismic responses match the observations to the noise level. Despite instabilities at early generative times, the approach provides meaningful predictions and uncertainty quantification. The comparison with analytical velocities and the posterior pdf allows evaluating accuracy and limitations of flow maps for approximate posterior inference.
\end{abstract}

\textbf{Lin Zhou:} Conceptualization, Methodology, Software, Formal analysis, Validation, Writing – original draft.
\textbf{Roberto Miele:} Conceptualization, Methodology, Software, Formal analysis, Validation, Writing - review \& editing.
\textbf{Zhaoqi Gao:} Supervision.
\textbf{Jinghuai Gao:} Supervision.
\textbf{Niklas Linde:} Supervision, Conceptualization, Methodology, Formal analysis, Validation, Writing - original draft.


\section{Introduction}
\label{intro}

Adequate spatial representations of subsurface heterogeneity \citep{LINDE201586} and uncertainty quantification (UQ) \citep{LINDE2017166} are essential when making inferences from geophysical data for various applications. 
Following the revolutionary advances in generative modeling 
\citep{LeCun}, the Earth sciences community has increasingly been looking into ways to leverage these advances to develop custom-made and flexible subsurface representations. Deep generative models are trained by optimization on large datasets to learn mappings from simple, sometimes low-dimensional, and tractable distributions to complex high-dimensional data distributions. The variational autoencoder (VAE) \citep{Kingma_Welling}, the first successful and widely adopted approach, encodes the data distribution using a low-dimensional latent space. This custom-made and non-linear dimensionality reduction technique was found to outperform standard model compression techniques used for model parameterizations 
\citep{LALOY2017387}. 
\cite{LALOY2017387} successfully performed probabilistic inversion by perturbing the corresponding latent variables within a Markov chain Monte Carlo (MCMC) inversion. Many studies have subsequently explored alternative methodologies to perform inversion and data assimilation using VAE \citep{CANCHUMUNI201987, LOPEZALVIS2021104762}.

Generative adversarial networks (GANs) \citep{Goodfellow} quickly replaced VAEs as the method of choice for generative modeling. Adversarial training led to significant performance improvements on image generation tasks, but the need to adequately balance two competing training objectives led also to  more challenging training. \citet{Laloy_etal_2018} presented the first application of GANs for geostatistical modeling of subsurface geological formations and performed probabilistic inverse modeling using MCMC. As for VAE, a large range of inversion methodologies have been applied to invert the latent variables of GANs. For instance, \citet{Mosser2020} used approximate Metropolis-adjusted Langevin to infer geological models given seismic data. \citet{BAO2020125443} relied on ES-MDA to invert for channel structures using both flow and transport data.

For general image generation tasks, VAE and GAN approaches have been largely replaced by diffusion-based generative models and other transport-related formulations. Diffusion models were first introduced by \citet{sohldickstein2015deepunsupervisedlearningusing}, but it was after the introduction of more efficient formulations by \citet{ho2020denoisingdiffusionprobabilisticmodels} and \citet{song2021scorebased} that these techniques became applicable for general generative tasks and were widely adopted. Diffusion models proceed by a forward diffusion process that gradually perturbs instances drawn from the data distribution into noise realizations, approximately drawn from a predefined Gaussian distribution, and a backward (generative) diffusion process in which samples from the noise distribution are mapped into samples from the data distribution. The critical element of denoising score matching \citep{song2021scorebased} is to learn a denoiser or a score function, using a deep neural network, to determine the update direction of the backward diffusion. Diffusion models are mathematically elegant and the training is much more stable than for GANs, while often offering superior performance \citep{Dhariwal2021diffusionmodels}. 

\citet{Mosser_2023} was the first to explore diffusion models for geological facies modeling.  \citet{Ovanger2025} assessed the quality of realizations after training on truncated Gaussian random fields. \citet{DIFEDERICO2025105755} relied on a latent diffusion model to simulate geofacies and performed inversion using ES-MDA. \citet{LEE2025105750} considered diffusion modeling for generating conditional reservoir models. \citet{Zhan_etal_2025} investigated latent diffusion models for geological generative modeling and other tasks in hydrogeology (inversion and surrogate modeling). \citet{MieleLinde2026} demonstrated superior generative performance of diffusion models for bivariate geological modeling compared with GANs and VAEs. They further proposed modifications to the most popular algorithm for diffusion-based non-linear inverse modeling, so-called diffusion posterior sampling \citep[DPS]{chung2023diffusion}, to achieve fast and noise-robust posterior sampling with high accuracy. In this formulation, referred to as Corrected DPS (CDPS), posterior sampling is performed directly through backward diffusion steps using denoising scores calculated with respect to the posterior probability density function (pdf). 

Newer developments in deep generative modeling are offered by conditional flow matching \citep{lipman2023flowmatching} and the more general stochastic interpolant framework \citep{albergo2023stochastic, albergo2025unifying}. These approaches define two end-member distributions (e.g., uncorrelated Gaussian noise and the data distribution of interest) with the transport between the two being pre-defined by a linear or non-linear interpolation. Training consists of learning the velocity field transporting a sample drawn from one distribution to the other. Generative modeling is achieved by solving an ordinary differential equation (ODE) or a stochastic differential equation (SDE). 
Making specific choices of the end-members, interpolation functions, and noise models allow the most popular diffusion-based models to be recovered as special cases. These transport-based approaches can be seen as efficient implementations of continuous normalizing flows \citep{grathwohl2018ffjordfreeformcontinuousdynamics}. 
The flexibility of conditional flows and stochastic interpolants enable efficient transport, often defined with respect to an optimal transport objective \citep{lipman2023flowmatching}. Stochastic interpolants are also suited to sample from adjacent distributions as transport can be achieved without assuming that one of the end-members is a Gaussian as in diffusion models \citep{albergo2024stochasticinterpolantscouplings}. Further, by sampling from the end-member distributions, they circumvent the limitation inherent to diffusion-based models that only sample approximately from the noise distribution during the forward diffusion. These advantages allow conditional flow matching and stochastic interpolants to obtain high-quality results with comparatively fewer time steps. Since the velocity and the score function are intimately related, it is also possible to transform the velocities into score functions and use them within score-based diffusion modeling frameworks.  \citet{boffi2025flowmapmatchingstochastic} introduced flow maps, building on stochastic interpolants, that integrate the probability flow ODEs between time-steps, thereby enabling, one-step and few-steps predictions.

In the Earth sciences, it is necessary to have access to comparatively fast approaches that sample from an approximate posterior pdf, as more formal methods based on MCMC or Sequential Monte Carlo are often prohibitively slow. In this paper, we adapt the CDPS formulation by \citet{MieleLinde2026} building on DPS  \citep{chung2023diffusion} to flow maps. Recent works in machine-learning have relied on DPS-related ideas to perform  inversion using conditional flows \citep{song2025flowmatchingposteriorsampling, kim2025flowdps}
without considering uncertainty by targeting the posterior pdf. In such settings, the scale of the guidance term used to perturb the velocity perturbations compared with the unconditional case have limited importance compared to applications demanding adequate UQ \citep{MieleLinde2026}.  \citet{Ghyselincks} use flow matching to learn an unconditional deep generative model that sample realizations mimicking large-scale categorical structural geology. They consider linear conditioning problems, but their inversion framework is heuristic, implying that the samples are only indirectly related to the posterior pdf. We combine four methodological features to allow fast approximate posterior sampling within the framework of flow matching and stochastic interpolants: (1) we use the improved likelihood approximation of \citet{MieleLinde2026} instead of the one by \citet{chung2023diffusion}; (2) we use flow maps to calculate the likelihood scores instead of relying on Tweedie's formula; (3) when solving the explicit Euler scheme we rely at each time-step on an average velocity derived from flow maps instead of instantaneous velocities and (4) we integrate the multiplicative factor of the likelihood score determining the velocity perturbations to obtain more stable results. The performance of the method is assessed on linear inverse problems (conditioning to borehole data) and non-linear problems (conditioning to fullstack seismic data).

Deep generative modeling in the Earth sciences enables sampling from complex spatial priors that cannot be adequately described by a standard geostatistical model. In this study, we take a step back and consider multi-Gaussian fields to compare our results with analytical solutions for the velocities and the posterior pdf. This allows comparing the performance of the proposed method in a principled way while identifying aspects that demand further attention in the future when more geologically-realistic priors pdf are to be considered.

\section{Methodology}
\subsection{Stochastic interpolants}
State-of-the-art deep generative modeling can be achieved using flow-based models transporting samples drawn from a base pdf $\rho_0$ to a target pdf $\rho_1$, by solving an ODE
\begin{equation}\label{OD}
    \dot{\textbf{x}}_t=\textbf{b}_t(\textbf{x}_t)   \quad \quad  \textbf{x}_{t=0} \sim \rho_0, 
\end{equation}

\noindent with $\textbf{b}_t:\mathbb{R}^d \rightarrow \mathbb{R}^d$ a velocity field to be learned such that $\textbf{x}_{t=1} \sim \rho_1$. The pdf $\rho_{t}$ at time $t$ satisfies a continuity equation 
\begin{equation}\label{CE}
    \partial\rho_t=-\nabla\cdot(\textbf{b}_t\rho_t) \quad \quad p_{t=0} \sim \rho_0. 
\end{equation}

Consider a stochastic interpolant \citep{albergo2023stochastic, albergo2025unifying}
\begin{equation}\label{SI}
    \textbf{I}_t(\textbf{x}_0,\textbf{x}_1)= \alpha_t \textbf{x}_0+ \beta_t \textbf{x}_1, 
\end{equation}

\noindent with linear interpolation of the form $\alpha_t=1-t$ and $\beta_t=t$ for which the respective time derivatives are $\dot{\alpha}_t = -1$ and $\dot{\beta}_t = 1$. Consider the case where $\textbf{x}_1$ is sampled from the data distribution $\rho_1$, and $\textbf{x}_0$ is sampled from a Gaussian noise distribution $\rho_0 = \mathcal{N}(0, \mathbf{I})$, where $\textbf{I}$ indicates the identity matrix. A given state $\textbf{x}_t$ at time $t$ has the velocity field $\textbf{b}_t(\textbf{x}_t)$
\begin{equation}\label{velocity}
  \begin{aligned}
    \textbf{b}_t(\textbf{x}_t)=\mathbb{E}[\dot{\textbf{I}}_t|\textbf{I}_t=\textbf{x}_t]= \dot{\alpha_t}\mathbb{E}[\textbf{x}_0|\textbf{I}_t]+\dot{\beta_t}\mathbb{E}[\textbf{x}_1|\textbf{I}_t]= \\ \dot{\alpha_t}\mathbb{E}[\textbf{x}_0|\textbf{I}_t]+\dot{\beta_t}\mathbb{E}[\frac{\textbf{x}_t-\alpha_t \textbf{x}_0}{\beta_t}|\textbf{I}_t]=\\  \frac{\dot{\beta_t}}{\beta_t}\textbf{x}_t+(\dot{\alpha_t}-\frac{\dot{\beta_t}\alpha_t}{\beta_t})\mathbb{E}[\textbf{x}_0|\textbf{I}_t]. 
     \end{aligned}
\end{equation}

\noindent The Gaussian probability path of the generative path is
\begin{equation}\label{velscore}
    \rho_t(\textbf{x}_t|\textbf{x}_1)=\mathbb{N}(\textbf{x}_t|\beta_t\textbf{x}_1,\alpha_t^2\textbf{I} ),
\end{equation}
which has the score function
\begin{equation}\label{SID}
    \textbf{s}_t(\textbf{x}_t|\textbf{x}_1) =\nabla_{\textbf{x}_t} \log\rho_t(\textbf{x}_t|\textbf{x}_1)=-\frac{1}{\alpha_t^2}(\textbf{x}_t-\beta_t\textbf{x}_1)
\end{equation}

\noindent and a corresponding marginal \citep{kim2025flowdps, lipman2023flowmatching}
\begin{equation}\label{score}
    \textbf{s}_t(\textbf{x}_t) =\nabla_{\textbf{x}_t} \log\rho_t(\textbf{x}_t)=\mathbb{E}_{\textbf{x}_1\sim q} [\nabla_x \log\rho(\textbf{x}_t|\textbf{x}_1)|\textbf{x}_t]=-\frac{1}{\alpha_t}\mathbb{E} [\textbf{x}_0|\textbf{x}_t]=-\frac{1}{1-t}\mathbb{E}[\textbf{x}_0|\textbf{x}_t]. 
\end{equation}

\noindent Combining Eqs. \ref{velocity} and \ref{score} allows expressing $\textbf{b}_t(\textbf{x}_t)$ in terms of the score function, as (see also Appendix A.3 in \citet{sabour2025testtime})
\begin{equation}\label{BTT}
    \textbf{b}_t(\textbf{x}_t)=
    \frac{\dot{\beta_t}}{\beta_t}\textbf{x}_t-(\dot{\alpha_t}\alpha_t-\frac{\dot{\beta_t}\alpha_t^2}{\beta_t})\textbf{s}_t(\textbf{x}_t)=
    \frac{1}{t}\textbf{x}_t+\frac{1 -t}{t}\textbf{s}_t(\textbf{x}_t). 
\end{equation}

\noindent The main difference with respect to score-based diffusion modeling \citep{song2021scorebased} is that instead of learning the score, it is the velocity that is learned when employing conditional flow matching \citep{lipman2023flowmatching} or stochastic interpolants \citep{albergo2023stochastic}. Even if the stochastic interpolant formulation is more general than conditional flow matching, the two coincide when considering linear interpolation and a Gaussian distribution for $\rho_0$ as done herein. The velocity can be learned efficiently using a quadratic objective function leading to more stable and robust training than for diffusion models \citep{lipman2023flowmatching}. 
Further, in standard diffusion formulations, the distribution reached by the forward noising process at a finite terminal time may only approximate the noise distribution used to initialize generation. Flow matching and stochastic interpolants instead prescribe the initial distribution $\rho_0$ directly, avoiding this issue. Nevertheless, sampling errors remain due to inaccuracies in the learned velocity field and the numerical discretization of the ODE.

An analytical solution for $\textbf{b}_t(\textbf{x}_t)$ exists when both $\rho_0$ and $\rho_1$ are Gaussian \citep{ahamed2026preconditionedflowmatching}. Considering $\rho_0 = \mathcal{N}(0, \mathbf{I})$ and $\rho_1 = \mathcal{N}(0, \Sigma$), one has $\Sigma_t=(1-t^2)\textbf{I}+t^2\Sigma$ with the corresponding score
\begin{equation}\label{BLA}
    \textbf{s}_t(\textbf{x}_t)=-\Sigma_t^{-1}\mathbf{x}_t. 
\end{equation}

\noindent Combining Eqs. \ref{BTT} and \ref{BLA} gives 
\begin{equation}\label{BLAS}
    \textbf{b}_t(\textbf{x}_t)=(t\Sigma-(1-t)\textbf{I})((1-t^2)\textbf{I}+t^2\Sigma)^{-1}\textbf{x}_t. 
\end{equation}

\noindent This analytical solution will be used to benchmark the trained stochastic interpolant for unconditional realizations.

\subsection{Stochastic interpolants for approximate posterior sampling}
We consider approximate posterior inference using conditional flow matching or stochastic interpolants inspired by the DPS method \citep{chung2023diffusion} in the CDPS variant by \citet{MieleLinde2026}, developed for diffusion models. Different DPS-inspired approaches have already been proposed for conditional flow matching \citep{kim2025flowdps, song2025flowmatchingposteriorsampling}. 

Using Bayes' rule, the conditional score can be expressed as \citep{song2021scorebased}
\begin{equation}\label{posterior_grad}
    \nabla_{\textbf{x}_t}\log p_t(\textbf{x}_t|\textbf{d}) = s_t(\textbf{x}_t|\textbf{d}) = \nabla_{\textbf{x}_t}\log p_t(\textbf{x}_t) + \nabla_{\textbf{x}_t}\log p_t(\textbf{d}|\textbf{x}_t). 
\end{equation}

\noindent Conditioning to data $\textbf{d}$ or a more informal guidance term (e.g., a text prompt) can be achieved by perturbing $\textbf{b}_t(\textbf{x}_t)$ \citep{sabour2025testtime, song2025flowmatchingposteriorsampling, kim2025flowdps}, which given our time convention, gives
\begin{equation}\label{BT}
    \textbf{b}_t(\textbf{x}_t|\textbf{d})=
    \frac{\dot{\beta_t}}{\beta_t}\textbf{x}_t-(\dot{\alpha_t}\alpha_t-\frac{\dot{\beta_t}\alpha_t^2}{\beta_t})s_t(\textbf{x}_t|\textbf{d})=\textbf{b}_t(\textbf{x}_t)+\frac{1 -t}{t}\nabla \log\rho_t(\textbf{d}|\textbf{x}_t). 
\end{equation}

\noindent The computation of the likelihood score, however, is intractable, as 
\begin{equation}\label{Eq: intract_likelihood}
    p_t(\textbf{d}|\textbf{x}_t) = \int{p(\textbf{d}|\textbf{x}_1)p(\textbf{x}_1|\textbf{x}_t)d\textbf{x}_1}.
\end{equation}

\citet{chung2023diffusion} propose an approximation of the expected mean of $p(\textbf{x}_1|\textbf{x}_t)$ using the denoiser of the diffusion model, $\hat{\textbf{x}}_1^{(t)} = \mathbb{E}[\textbf{x}_1|\textbf{x}_t]$, and $p(\textbf{d}|\textbf{x}_t) \simeq p(\textbf{d}|\hat{\textbf{x}}_1^{(t)})$, which leads to
\begin{equation}\label{Eq: xhat_likelihood}
    \nabla_{\textbf{x}_t} \log  p(\textbf{d}|\textbf{x}_t) \simeq \nabla_{\textbf{x}_t} \log p(\textbf{d}|\hat{\textbf{x}}_1^{(t)}).
\end{equation}

\noindent Assuming Gaussian data errors, \citet{chung2023diffusion} use the likelihood 
\begin{equation}\label{Eq: like_gen_dps}
    p(\textbf{d}|\hat{\textbf{x}}_1^{(t)}) = \frac{1}{\sqrt{(2\pi)^n\sigma_\textbf{d}^{2n}}}\exp{\left(-\frac{||\mathcal{F}(\hat{\textbf{x}}_1^{(t)})-\textbf{d}||_2^2}{2\sigma_\textbf{d}^2}\right)}, 
\end{equation}

\noindent where $\sigma_\textbf{d}$ is the standard deviation of the data noise (assumed to be uncorrelated and homoscedastic) $\epsilon_\textbf{d}$, leading to 
\begin{equation}\label{Eq: grad_like_gen_dps}
    \nabla_{\textbf{x}_t}\log p(\textbf{d}|\textbf{x}_t) \simeq \nabla_{\textbf{x}_t}\log p(\textbf{d}|\hat{\textbf{x}}_1^{(t)}) = -\frac{1}{2\sigma_\textbf{d}^2} \nabla_{\textbf{x}_t} ||\mathcal{F}(\hat{\textbf{x}}_1^{(t)})-\textbf{d}||_2^2.
\end{equation}

Since this approximation does not account for errors in the $\hat{\textbf{x}}_1^{(t)}$ estimates, DPS results in biased estimates and a too low variance. \citet{MieleLinde2026} introduced CDPS that yielded superior performance with respect to DPS, particularly for non-linear inverse problems. 
Consider the forward problem at time \textit{t }
\begin{equation}\label{Eq: newinverse}
    \textbf{d} = \mathcal{F}(\hat{\textbf{x}}_1^{(t)}+\epsilon_{\hat{\textbf{x}}_1}^{(t)}) + \epsilon_\textbf{d}.
\end{equation}

\noindent In CDPS, the likelihood approximation accounts for the error $\epsilon_{\hat{\textbf{x}}_1}^{(t)}$ that is large at early generative steps and decreases with time. An error model is estimated offline after training using $N$ randomly selected training realizations. 
For the $n$-th realization, the prediction error, denoted by $\boldsymbol{\varepsilon}_{n}^{(t)}$, is calculated as the difference between the true n-th model $\mathbf{x}_{1,n}$ and its one-step prediction $\hat{\mathbf{x}}_{1,n}^{(t)}$. 
The mean prediction error is
\begin{equation}\label{Eq:error_mean}
    \mu_{\hat{\textbf{x}}_1}^{(t)}
    =
    \frac{1}{N}
    \sum_{n=1}^{N}
    \boldsymbol{\varepsilon}_{n}^{(t)},
\end{equation}

\noindent and its covariance is
\begin{equation}\label{Eq:error_covariance}
 \Sigma_{\hat{\textbf{x}}_1}^{(t)} =
    \frac{1}{N}
    \sum_{n=1}^{N}
    \left(
        \boldsymbol{\varepsilon}_{n}^{(t)}
        -
        \mu_{\hat{\textbf{x}}_1}^{(t)}
    \right)
    \left(
        \boldsymbol{\varepsilon}_{n}^{(t)}
        -
        \mu_{\hat{\textbf{x}}_1}^{(t)}
    \right)^{\mathrm T}.
\end{equation}

\noindent Assuming a Gaussian distribution, we have $p(\epsilon_{\hat{\textbf{x}}_1}^{(t)}) = \mathcal{N}(\mu_{\hat{\textbf{x}}_1}^{(t)},\Sigma_{\hat{\textbf{x}}_1}^{(t)})$ and $p(\epsilon_\textbf{d}) = \mathcal{N}(0,\sigma_\textbf{d}^2\textbf{I}) = \mathcal{N}(0,\Sigma_\textbf{d})$, the likelihood approximation  $p(\textbf{d}|\hat{\textbf{x}}_1^{(t)})$ is
\begin{equation}\label{Eq: nonlin_like}
    p(\textbf{d}|\textbf{x}_t) \simeq p(\textbf{d}|\hat{\textbf{x}}_1^{(t)}) = \mathcal{N}( \mathcal{J}_{\hat{\textbf{x}}_1^{(t)}}\mu_{\hat{\textbf{x}}_1}^{(t)},\tilde{\Sigma}_\textbf{d}^{(t)}),
\end{equation}

\noindent  where $\tilde{\Sigma}_\textbf{d}^{(t)} = \mathcal{J}_{\hat{\textbf{x}}_1^{(t)}}^T \Sigma_{\hat{\textbf{x}}_1}^{(t)} \mathcal{J}_{\hat{\textbf{x}}_1^{(t)}} + \Sigma_\textbf{d}$. The first term propagates the reconstruction error into the data domain using the Jacobian matrix of the forward operator $\mathcal{J}_{\hat{\textbf{x}}_1^{(t)}}$. The likelihood score is then expressed as  
\begin{equation}\label{Eq: calculate_likelihood}
    \nabla_{\textbf{x}_t} \log  p(\textbf{d}|\textbf{x}_t) \simeq \nabla_{\textbf{x}_t} \log  p(\textbf{d}|\hat{\textbf{x}}_1^{(t)}) = -\frac{1}{2}\nabla_{\textbf{x}_t} \left[(\mathcal{F}(\hat{\textbf{x}}_1^{(t)}) +  \mathcal{J}_{\hat{\textbf{x}}_1^{(t)}}\mu_{\hat{\textbf{x}}_1}^{(t)}-\textbf{d})^T \tilde{\Sigma}_\textbf{d}^{-1^{(t)}} (\mathcal{F}(\hat{\textbf{x}}_1^{(t)}) +  \mathcal{J}_{\hat{\textbf{x}}_1^{(t)}} \mu_{\hat{\textbf{x}}_1}^{(t)}  -\textbf{d})\right].
\end{equation}

An analytical solution for $\textbf{b}_t(\textbf{x}_t|\textbf{d})$ exists for Gaussian linear inverse problems ($\mathcal{F}({\textbf{x}})=\textbf{A}{\textbf{x}})$. With a prior $\rho_1 = \mathcal{N}(0, \Sigma$), the posterior mean and covariance are given by \citep{tarantola2005inverse} 
\begin{equation}\label{Eq: postmean}
    \tilde{\boldsymbol{\mu}} = (\textbf{A}^T\boldsymbol{\Sigma_\textbf{d}}^{-1}\textbf{A}+\boldsymbol{\Sigma}^{-1})^{-1}\textbf{A}^T\boldsymbol{\Sigma_\textbf{d}^{-1}}\textbf{d}
\end{equation}
and 
\begin{equation}\label{Eq: postcov}
    \tilde{\boldsymbol{\Sigma}} = (\textbf{A}^T\boldsymbol{\Sigma_\textbf{d}}^{-1}\textbf{A}+\boldsymbol{\Sigma}^{-1})^{-1},
\end{equation}
respectively.

Similar to Eq. \ref{BLAS}, the analytical expression for $\textbf{b}_t(\textbf{x}_t|\textbf{d})$ mapping from $\rho_0 = \mathcal{N}(0, I)$ to $\tilde{\rho_1}= \mathcal{N}(\tilde{\boldsymbol{\mu}}, \tilde{\boldsymbol{\Sigma}})$ is 

\begin{equation}\label{BLAS_POST}
    b_t(\textbf{x}_t|\textbf{d})=(t\tilde{\Sigma}-(1-t)\textbf{I})((1-t^2)\textbf{I}+t^2\tilde{\Sigma})^{-1}(\textbf{x}_t-t\tilde{\boldsymbol{\mu}})+\tilde{\boldsymbol{\mu}}. 
\end{equation}
This expression will be used to assess the performance of the proposed method when considering linear inverse problems.

\subsection{Approximate probabilistic inversion with flow maps}
\label{sec:2.3}
\citet{boffi2025flowmapmatchingstochastic} introduced flow maps that leverage stochastic interpolants to predict the mean velocity between times \textit{s} and \textit{t}. A flow map $\textbf{X}_{s,t}:\mathbb{R}^d \rightarrow \mathbb{R}^d$ is the unique map
\begin{equation}\label{Eq: flow}
    \textbf{X}_{s,t}(\textbf{x}_s)=\textbf{x}_t \quad \text{for all} \quad (s,t) \in [0,1]^2,
\end{equation}
where $\ \textbf{x}_{t\in [0,1]}$ is any solution to the probability ODE. It can be seen as an integrator of the probability ODE for an arbitrary $\ {t-s}$ step size. It can be expressed as \citep{sabour2025testtime}
\begin{equation}\label{Eq: forward_process}
    \textbf{X}_{s,t}(\textbf{x}_s)=\textbf{x}_s+(t-s)\textbf{v}_{s,t},
\end{equation}

\noindent where $\ \textbf{v}_{s,t} $ is the average velocity between $\ \textbf{x}_s $ and $\ \textbf{x}_t $. 
In this work, we train the flow map using Algorithm 3 in \citet{boffi2025flowmapmatchingstochastic}. 
For a minibatch of $M$ samples, the empirical flow map matching objective is defined as
\begin{equation}
\begin{aligned}
\widehat{\mathcal{L}}_{\mathrm{FMM}}=\frac{1}{M}\sum_{i=1}^{M}\Bigg[&\left|\partial_{t_i}\hat{\mathbf{X}}_{s_i,t_i}\left(\hat{\mathbf{X}}_{t_i,s_i}
\left({\mathbf{I}}_{t_i}\right)\right)-\dot{\mathbf{I}}_{t_i}
\right|^2 +\left|\hat{\mathbf{X}}_{s_i,t_i}\left(\hat{\mathbf{X}}_{t_i,s_i}\left({\mathbf{I}}_{t_i}\right)\right)-{\textbf{I}}_{t_i}\right|^2\Bigg],
\end{aligned}
\label{eq:fmm_training_loss}
\end{equation}

\noindent  where $\hat{\mathbf{X}}_{s,t}$ denotes the parameterized flow map and $\dot{\mathbf{I}}_{t_i}$ is the velocity of the stochastic interpolant defined in Eq.~\ref{SI}. Starting from $\mathbf{I}_{t_i}$, the reverse map $\widehat{\mathbf{X}}_{t_i,s_i}$ first transports the state from $t_i$ to $s_i$, after which $\widehat{\mathbf{X}}_{s_i,t_i}$ maps it back to $t_i$. The first term matches the derivative of the flow map with the interpolant velocity, thereby supervising the transport dynamics. The second term enforces flow map consistency by penalizing the discrepancy between the original state $\mathbf{x}_{t_i}$ and the state recovered after the reverse and forward mappings. 

Given a vector $\ \mathbf{\tau} $ of \textit{N} times starting at 0 and ending at 1, 
Algorithm \ref{Alg: flow_i} generates an unconditional sample \(\mathbf{x}_1=\mathbf{x}_{\tau(N)}\) by drawing an initial state from \(\rho_0\) and successively applying the flow map. Approximate conditional sampling from the posterior pdf is achieved by considering the likelihood score at each $i$ generative steps, following
\begin{equation}\label{Eq: fixed_gradient_likelihood}
\begin{aligned}
     \quad   \mathbf{x}_{\tau(i+1)}=\mathbf{X}_{\tau(i),\tau(i+1)}  (\mathbf{x}_{\tau(i)})+ \int_{\mathbf{\tau}(i)}^{\mathbf{\tau}(i+1)} (\frac{1-t}{t}) \nabla_{\textbf{x}_{\tau(i)}}\log p_{\tau(i)}(\textbf{d}|\hat{\textbf{x}}_1^{\tau(i)})dt = \\
    \quad \mathbf{X}_{\tau(i),\tau(i+1)} ( \mathbf{x}_{\tau(i)})+  \left[ \log t -t \right]_{\tau(i)}^{\tau(i+1)}  \nabla_{\textbf{x}_{\tau(i)}}\log p_{\tau(i)}(\textbf{d}|\hat{\textbf{x}}_1^{\tau(i)}),
\end{aligned}
\end{equation}
with which we define the conditional sampling, shown in Algorithm \ref{Alg: conditional_flow}.

\begin{algorithm}[H]
\caption{Unconditional flow sampling}
\label{Alg: flow_i}
\begin{algorithmic}[1]
\State Draw $\mathbf{x}_{\boldsymbol{\tau}(1)} \sim \rho_0$
\For{$i=1,\ldots,N-1$}
    \State $\mathbf{x}_{\boldsymbol{\tau}(i+1)}
    \gets
    \mathbf{X}_{\boldsymbol{\tau}(i),\boldsymbol{\tau}(i+1)}
    \left(\mathbf{x}_{\boldsymbol{\tau}(i)}\right)$
\EndFor
\end{algorithmic}
\end{algorithm}

\begin{algorithm}[H]
\caption{Conditional flow sampling}
\label{Alg: conditional_flow}
\begin{algorithmic}[1]
\State Draw $\mathbf{x}_{\boldsymbol{\tau}(1)} \sim \rho_0$
\State $\mathbf{x}_{\boldsymbol{\tau}(2)}
\gets
\mathbf{X}_{\boldsymbol{\tau}(1),\boldsymbol{\tau}(2)}
\left(\mathbf{x}_{\boldsymbol{\tau}(1)}\right)$

\For{$i=2,\ldots,N-1$}
    \State $\mathbf{x}_{\boldsymbol{\tau}(i+1)}
    \gets
    \mathbf{X}_{\boldsymbol{\tau}(i),\boldsymbol{\tau}(i+1)}
    \left(\mathbf{x}_{\boldsymbol{\tau}(i)}\right)
    + \left[\log t-t\right]_{\tau(i)}^{\tau(i+1)}
    \nabla_{\mathbf{x}_{\tau(i)}}
    \log p_{\tau(i)}
    \left(\mathbf{d}\mid\hat{\mathbf{x}}_1^{\tau(i)}\right)$
\EndFor
\end{algorithmic}
\end{algorithm}

To avoid the singularity associated with $\frac{1-t}{t}$ at $t=0$, the first generative step does not consider conditioning data. This is not problematic as the reconstruction error $\sigma_{{\hat{x}_0},i}^{(0)}$ is very high, which leads to low likelihood scores, and the first timestep can be chosen to be arbitrarily small. The integration of $\frac{1-t}{t}$ is done to obtain an average weighting factor of the likelihood score. 
The flow map serves two purposes in the present algorithm: (1) it integrates the flow response between discretized time steps, implying that fewer time steps are needed compared with diffusion-based modeling, and (2) it provides high-quality $\ \hat{\textbf{x}}_1^{\tau(i)}$ as

\begin{equation}\label{Eq: one_step_flow}
    \hat{\textbf{x}}_1^{\tau(i)}=\mathbf{X}_{\tau(i),1}.
\end{equation}

\citet{sabour2025testtime} were the first to consider flow maps for inversion. They considered SDEs in which either only the stochastic term or also the drift are modified. To ensure unbiased sampling, they rely on sequential Monte Carlo (SMC) using importance weights. Our approximate method based on ODEs is simpler as each generation process is independent.

\subsection{Network architecture and flow-map training}
The chosen network is adapted from the UNet architecture employed in a previous study on diffusion-based seismic facies segmentation \citep{Lin11175213}. Its multiscale encoder-decoder backbone, residual blocks, skip connections, and attention modules are retained, while several modifications are introduced for the flow map parameterization. The original single diffusion time input ($t$) is replaced by a pair of flow times $(s,t)$; at the same time, the components used to process and incorporate conditioning information were removed, including a separate conditional encoding pathway, feature-modulation modules, and a conditional Transformer in the network's bottleneck. The resulting network takes $(\mathbf{x}_s,s,t)$ as input and outputs the spatially resolved average velocity field $\mathbf{v}_{s,t}(\mathbf{x}_s)$. The network configuration is summarized in Appendix A. The two times are encoded separately using sinusoidal embeddings and multilayer perceptrons. Their embeddings are concatenated into a joint temporal representation and injected into the residual blocks at each resolution level, enabling a single network to represent average velocity fields over different transport intervals.

As described in Section~\ref{sec:2.3}, the flow map network is in the probabilistic inversion setting used for both small time steps and one-step predictions from $s$ to $t=1$. 
To ensure high-quality predictions in both settings, we introduce a sampling strategy of the $(s,t)$  pairs used for training, such that their distribution covers an equal number of small time-steps and one-step intervals. To achieve this, the starting time is sampled uniformly as $s\sim\mathcal{U}(0,1)$, and the target time is generated according to
\begin{equation}\label{Eq:s_t}
    t= \begin{cases}  1, & z=1,\\[1mm] \operatorname{clip}(s+\Delta t,0,1), & z=0,
    \end{cases}
    \qquad
    z\sim\operatorname{Bernoulli}(0.5),
    \quad
    \Delta t\sim\mathcal{U}(-0.05,0.05).
\end{equation}

Thus, half of the sampled time pairs are used to train one-step mappings from intermediate times to the endpoint $t=1$, whereas the remaining pairs train small time transitions between neighboring times. The clipping operation ensures that all sampled times remain within $[0,1]$. We set $|\Delta t| \leq 0.05$ as all unconditional and conditional experiments in our study employ at least 20 sampling steps over the normalized interval $[0,1]$, that is, a maximum nominal interval of $1/20=0.05$. 

This strategy differs from the original diagonal-annealing scheme proposed by \cite{boffi2025flowmapmatchingstochastic}, which samples
\begin{equation}
    t\sim\mathcal{U}(0,1),\qquad
    s=\operatorname{clip}(t+\epsilon_k,0,1),\qquad
    \epsilon_k\sim\mathcal{U}(-\delta_k,\delta_k),
\end{equation}
with $\delta_k$ progressively increasing from 0.05 to 1. This strategy aims at learning general mappings between arbitrary time pairs, but it does not explicitly assign samples to $t=1$. 

\begin{figure}
    \centering
        \includegraphics[width=1\linewidth]{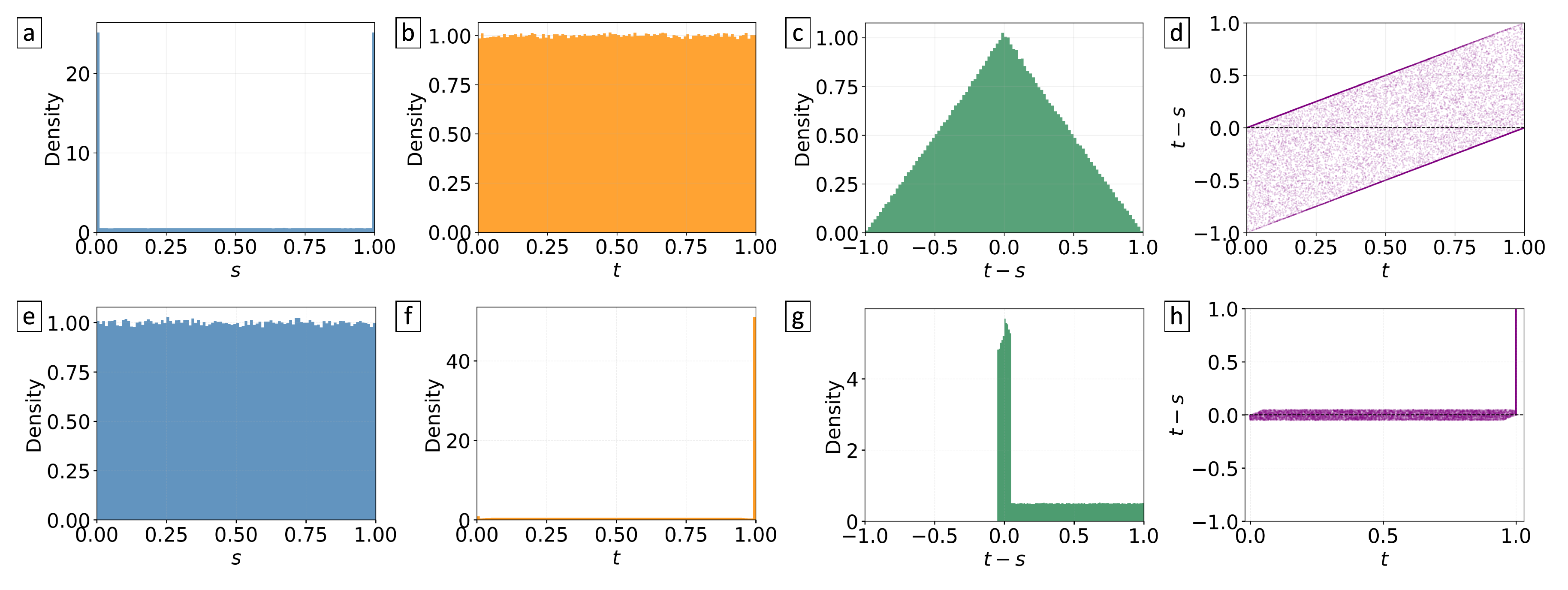}
\caption{Empirical distribution of the sampled time pairs used for training in the original flow map formulation ($\delta=1$; top row) and our proposed sampling strategy (bottom row). The subgraphs (a, e), (b, f), and (c, g) show the empirical distributions of $s$, $t$, and $t-s$, respectively, while subgraphs (d, h) show the scatter plots of $t-s$ against $t$.}
\label{fig:time_pair_distribution}
\end{figure}

Figure~\ref{fig:time_pair_distribution} compares the resulting time-pair distributions. As shown in Figure.~\ref{fig:time_pair_distribution}(a)-(d), the original strategy by \cite{boffi2025flowmapmatchingstochastic} produces an approximately uniform distribution of $t$, strong boundary concentrations in $s$ caused by clipping, and a broad triangular distribution of $t-s$, thereby covering a wide range of time increments. In contrast, our proposed strategy produces a uniform distribution of $s$ and a pronounced concentration at $t=1$ shown in Figure~\ref{fig:time_pair_distribution}(e)-(h). Its $t-s$ distribution consists of a sharp peak at small values, corresponding to small time steps, and a component spanning $[0,1]$ uniformly, corresponding to one-step endpoint predictions.

\subsection{Performance metrics}
For unconditional generation, the consistency of the learned prior distribution is evaluated by comparing the generated realizations with the reference ensemble in terms of their mean, standard deviation, and semivariograms. For inversion, three metrics are employed: the weighted root mean square error (WRMSE), the structural similarity index measure (SSIM) \citep{Wang2004}, and the logarithmic scoring rule (LogS) \citep{Good1952}.
The WRMSE is defined as
\begin{equation}
\mathrm{WRMSE}=\sqrt{\frac{1}{N}\sum_{i=1}^{N}\left(\frac{d_i^{\mathrm{obs}}-\hat{d}_i}{\sigma_\textbf{d}}\right)^2},
\label{eq:wrmse}
\end{equation}
where $\mathbf{d}^{\mathrm{obs}}$ and $\mathbf{\hat{d}}$ denote the observed and predicted conditioning data, respectively, and $N$ is the number of valid data samples. Data-consistent results are obtained when the WRMSE is close to 1.

The structural similarity between the predicted and reference models is evaluated using the structural similarity index measure (SSIM). For two local windows $\mathbf{u}$ and $\mathbf{v}$, the SSIM is defined as
\begin{equation}
\mathrm{SSIM}(\mathbf{u},\mathbf{v}) = \frac{(2\mu_{\mathbf{u}}\mu_{\mathbf{v}}+C_1)
(2\sigma_{\mathbf{uv}}+C_2)}{(\mu_{\mathbf{u}}^2+\mu_{\mathbf{v}}^2+C_1)
(\sigma_{\mathbf{u}}^2+\sigma_{\mathbf{v}}^2+C_2)},
\label{eq:SSIM}
\end{equation}
where $\mu_{\mathbf{u}}$ and $\mu_{\mathbf{v}}$ are the local means, $\sigma_{\mathbf{u}}^2$ and $\sigma_{\mathbf{v}}^2$ are the local variances, and $\sigma_{\mathbf{uv}}$ is the local covariance between the two windows. Following the original formulation~\citep{Wang2004} and previous applications to geological generative modeling~\citep{LEVY2023105263,MIELE2024105622}, a sliding-window size of $M=7$ is used, with $C_1=0.01$ and $C_2=0.03$. The resulting SSIM value is computed over the image and averaged over all local windows. A value closer to one indicates greater structural similarity between the predicted and reference models.

Finally, the probabilistic consistency of the inferred posterior distribution with the observed data is evaluated using the LogS. The LogS is defined as
\begin{equation}
\mathrm{LogS}(\hat p,\mathbf{x}_1)=-\log \hat{p}(\mathbf{x}_1),
\label{eq:logS}
\end{equation}
where $\hat{p}$ denotes the probability density inferred from the posterior realizations and $\mathbf{x}_1$ denotes the true test model. The LogS evaluates the probability that the inferred posterior pdf assigns to the true model, a lower LogS indicates a higher-quality estimate.

\section{Results}

\subsection{Study case}
\begin{figure}
    \centering
    \includegraphics[width=1\linewidth]{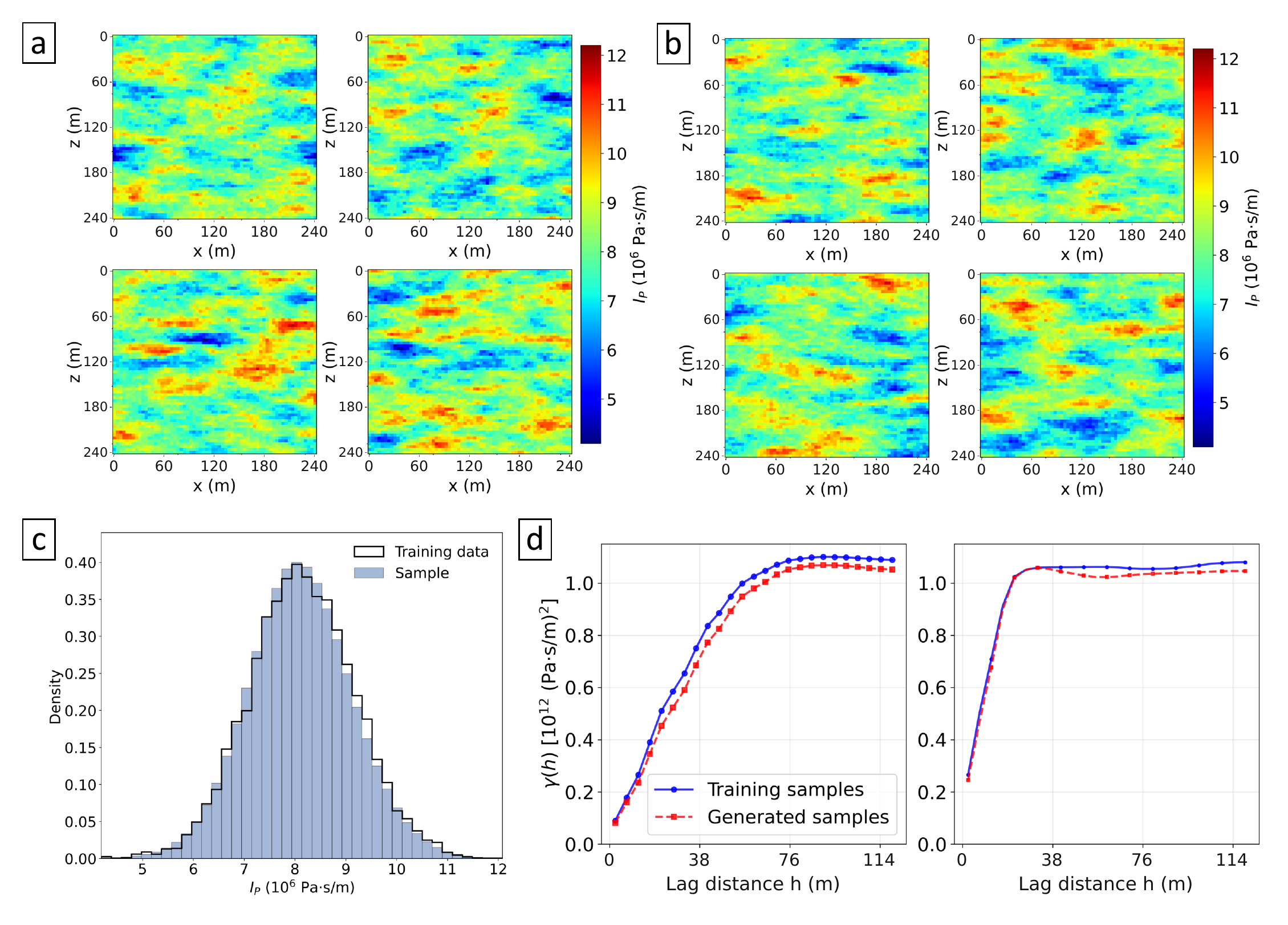}
    \caption{Comparison of impedance samples and their statistical properties. (a) Representative impedance samples from the training dataset and (b) impedance realizations obtained by unconditional sampling. (c) Comparison of the marginal impedance distributions. (d) Comparison of the average directional semivariograms in the horizontal and vertical directions
    .}
    \label{fig:unconditional_evaluation}
\end{figure}

We model acoustic impedance ($I_p$) as a multi-Gaussian random field on a grid of $64\times64$ cells, with a mean of $8.14\times10^6$~Pa$\cdot$s/m and a standard deviation of $1.03\times10^6$~Pa$\cdot$s/m (Figure~\ref{fig:unconditional_evaluation}(c)). We assign a grid spacing of approximately 3.82~m in both directions, giving a spatial extent of approximately $244~\mathrm{m}\times244~\mathrm{m}$. We use a spherical variogram with a horizontal range of 18 cells (68.8~m) and a vertical range of 6 cells (22.9~m).
We use a training dataset of 4500 sequential Gaussian simulations (Figure~\ref{fig:unconditional_evaluation}(a)), of which 4,275 (95\%) were used for training and 225 (5\%) for validation. The impedance values were standardized during training and transformed back to the original physical units for evaluation.

All experiments were implemented in Python 3.8 using PyTorch 1.10.0 with CUDA 11.3 and conducted on an NVIDIA GeForce GTX TITAN X GPU. The flow map network was trained for 2,000 epochs using the Adam optimizer with an initial learning rate of $2\times10^{-4}$ and a batch size of 16. Routine checkpoints were saved every 40 epochs, while additional checkpoints were retained whenever the validation Kullback-Leibler (KL) divergence improved. 

\begin{figure}
        \centering
        \includegraphics[width=0.6\linewidth]{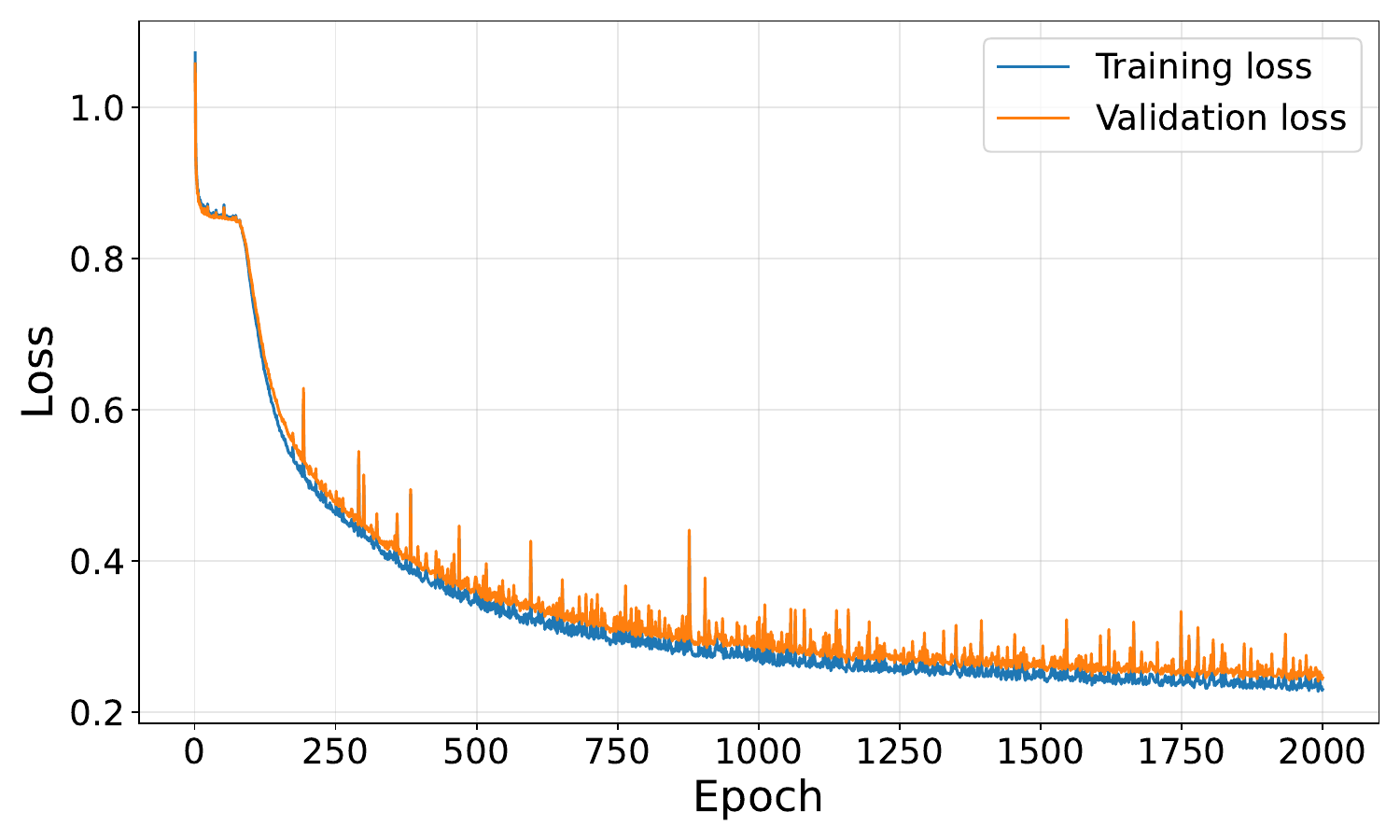}
        \caption{Evolution of the training and validation loss over 2000 epochs.}
    \label{fig:training_loss}
\end{figure}

Figure~\ref{fig:training_loss} shows the training and validation loss curves. The validation loss measures the average flow map regression error, whereas generative performance also depends on the distributional accuracy of the learned flow map and the accumulation of errors over successive sampling steps. Unconditional samples generated at each saved checkpoint were compared with the validation dataset using the KL divergence between their marginal impedance distributions, together with differences in the mean and standard deviation.
Table~\ref{tab:epoch_choice} compares unconditional sampling results across training epochs in terms of KL divergence and absolute differences in mean and standard deviation relative to the training data. For each checkpoint, we generated 1,000 unconditional impedance realizations and used them to compute all three metrics. Based on these three metrics, we selected the checkpoint at epoch 545 for subsequent experiments.

\begin{table}
    \centering
    \caption{Comparison of unconditional generation across training checkpoints, in terms of mean and standard deviation (Std.) of the generated samples, corresponding Kullback-Leibler (KL) divergence, and the absolute error mean and standard deviation ($E_\mu$ and $E_\sigma$, respectively).  The mean, Std., $E_\mu$, and $E_\sigma$ are reported in units of $10^{6}\,\mathrm{Pa}\cdot\mathrm{s}/\mathrm{m}$. Epoch 545 was retained due to its comparatively low KL divergence and standard deviation error.}
    \begin{tabular}{ccccccc}
        \hline
        Epoch & Mean  & Std. & KL divergence & $E_\mu$ & $E_\sigma$  \\
        \hline
        320  & 8.1747 & 0.9821  &0.00807 & 0.0343 & 0.0450   \\
        475  & 8.1317 & 0.9815  &0.00772 & 0.0087 & 0.0456   \\
        500  & 8.1575 & 0.9787  &0.00826 & 0.0171  & 0.0484  \\
        545  & 8.1132 & 1.0292  &0.00585 & 0.0272  & 0.0021  \\
        560  & 8.1878 & 0.9999  &0.00720 & 0.0474  & 0.0272  \\
        760  & 8.1124 & 0.9926  &0.00675 & 0.0280  & 0.0345  \\
        1190 & 8.1664 & 1.0350  &0.00570 & 0.0260 & 0.0079   \\
        \hline
    \end{tabular}
    \label{tab:epoch_choice}
\end{table}

\begin{figure}
    \centering
\includegraphics[width=1\linewidth]{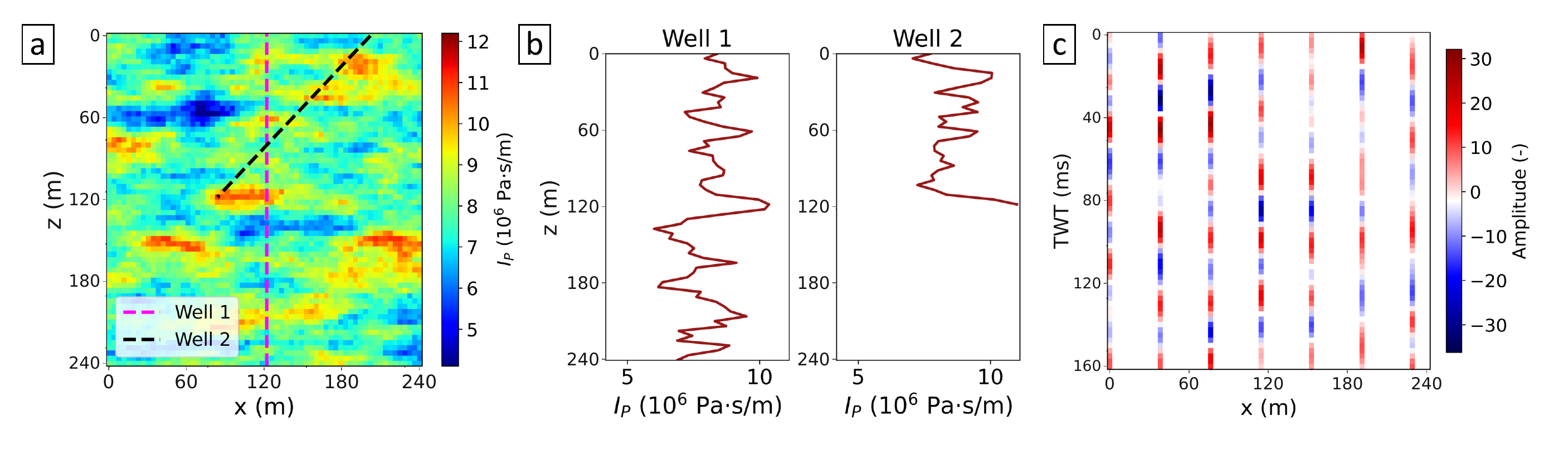}
    \caption{Test model used for probabilistic inverse modeling. (a) Reference impedance model and the location of the two wells for linear inversion. (b) The noisy well-log data used for the linear inversion; (c) Seven seismic traces used for the nonlinear inversion.}
    \label{fig:test model}
\end{figure}

One impedance realization obtained by sequential Gaussian simulation was selected as the test model (Figure~\ref{fig:test model}(a)). The proposed framework was evaluated for linear and nonlinear conditioning data. 

For the linear case, the impedance traces at two well locations, indicated by the dashed lines in Figure~\ref{fig:test model}(a), were used as direct conditioning observations. The corresponding well traces are shown in Figure~\ref{fig:test model}(b). 
A Gaussian data error with a standard deviation of $\sigma_d=0.2$ in the normalized impedance domain was added to the well-log observations.

For the nonlinear case, sparse synthetic seismic observations were generated from the same reference impedance model. Seven impedance traces at lateral indices 
approximately 0, 38, 76, 115, 153, 191, and 229~m, respectively, were selected for seismic forward modeling. For each selected trace, the acoustic impedance was first converted into reflection coefficients according to
\begin{equation}\label{Eq: reflection coefficient}
R_i =
\frac{I_{P,i+1}-I_{P,i}}
{I_{P,i+1}+I_{P,i}},
\end{equation}
where $I_{P,i}$ denotes the acoustic impedance at the $i$-th vertical sample. 
The resulting reflection coefficient sequences were convolved with a zero-phase Ricker wavelet with a peak frequency of $f_p=25$~Hz and a peak amplitude of 100. 
We assumed Gaussian observation errors with a standard deviation of $\sigma_d=2$ in seismic amplitude units. Figure~\ref{fig:test model}(c) shows the seven seismic traces used for nonlinear conditioning.

\subsection{Unconditional modeling}
A total of 4,500 unconditional impedance realizations were generated for quantitative evaluation. Representative results are shown in Figure~\ref{fig:unconditional_evaluation}(b), while Figure~\ref{fig:unconditional_evaluation}(c) compares the marginal distribution of the generated impedance values with the training dataset. The two distributions are overall in close agreement: the generated samples have a mean impedance of $8.11\times10^{6}$ Pa·s/m and a standard deviation of $1.03\times10^{6}$ Pa·s/m, compared with $8.14\times10^{6}$ Pa·s/m and $1.03\times10^{6}$ Pa·s/m for the training dataset, respectively. 
%
Figure~\ref{fig:unconditional_evaluation}(d) compares their average directional semivariograms with those of the training data. The curves were calculated using 1,000 randomly selected training samples and 1,000 generated realizations. The generated samples closely reproduce the horizontal and vertical semivariograms of the training data, but the sill is slightly underestimated. 

\subsection{Inverse modeling}
\subsubsection{Error model of the one-step flow map}
Using the trained flow map network, the one-step flow map prediction error was evaluated using $N=256$ randomly selected training realizations. The empirical means and covariances were calculated using Eqs.~\ref{Eq:error_mean} and \ref{Eq:error_covariance}, respectively. 

\begin{figure}
    \centering
    \includegraphics[width=1\linewidth]{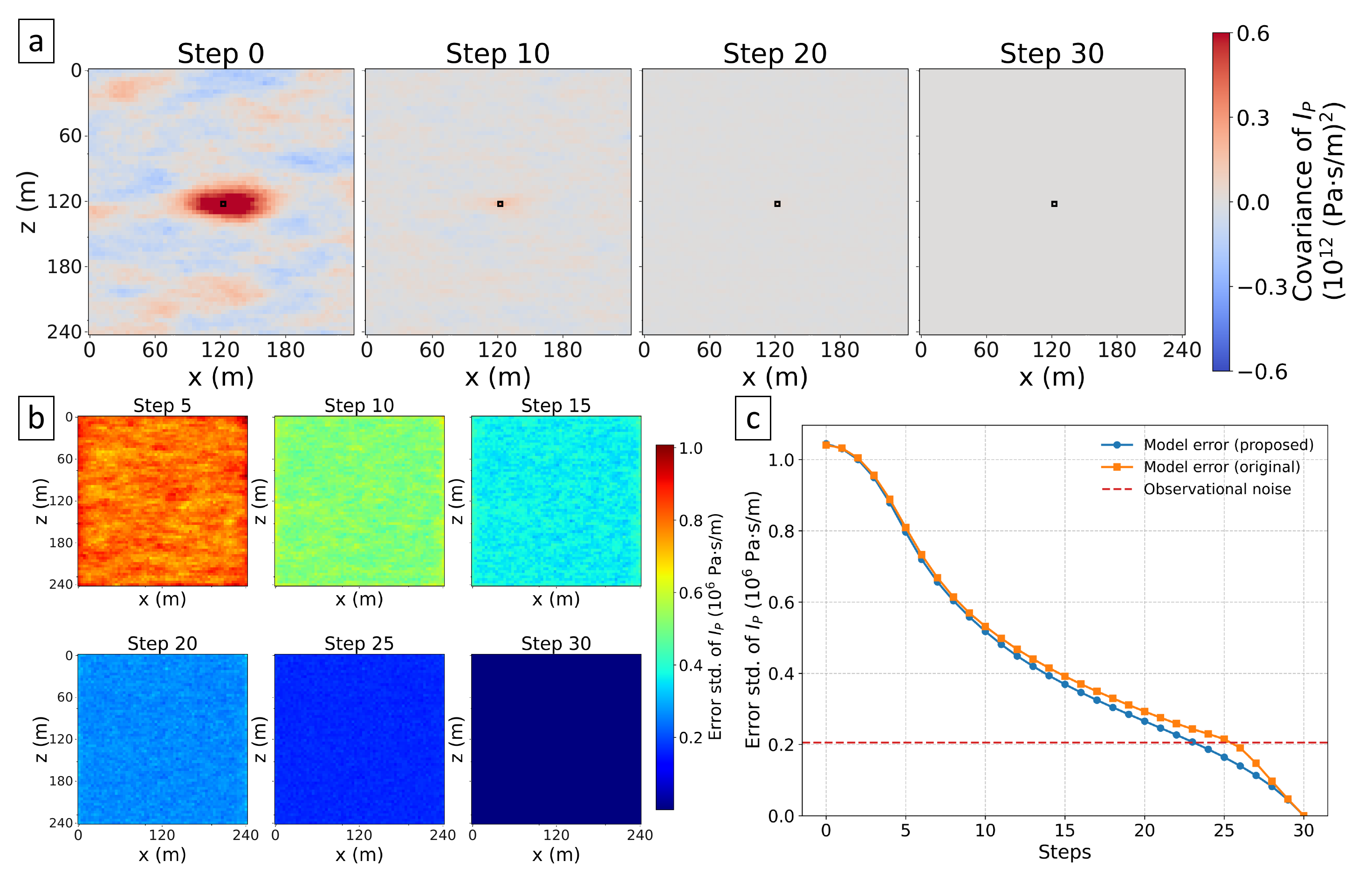}
    \caption{Visualization of the estimated error model of the flow-map predictions using $N=256$ randomly selected training realizations. (a) Off-diagonal covariance maps for a representative pixel. (b) Spatial distributions of the estimated error standard deviation obtained from the diagonal covariance entries at different sampling steps. (c) Average standard deviation of the diagonal covariance at different sampling steps.}
    \label{fig:error_model}
\end{figure}

Figure~\ref{fig:error_model}(a) illustrates the covariance between a representative pixel and all other pixels at selected sampling times. Figure~\ref{fig:error_model}(b) shows the diagonal covariance elements reshaped into the impedance domain, while Figure~\ref{fig:error_model}(c) summarizes their average standard deviation. 
Our sampling strategy (Figure~\ref{fig:time_pair_distribution}) 
yields slightly lower average prediction error standard deviations over much of the sampling process than the strategy by \citet{boffi2025flowmapmatchingstochastic}. The prediction error decreases as $s$ approaches the endpoint, indicating progressively more accurate endpoint predictions. It is also seen that the model error is larger than the assumed data errors for the considered well-log example during most of the sampling process. 

\subsubsection{Borehole conditioning results}
For the linear inversion experiment,
 500 conditional samples were generated to approximate the posterior pdf. Unless otherwise specified, all results presented below were obtained using 30 sampling steps.

\begin{figure}
\centering
\includegraphics[width=0.9\textwidth]{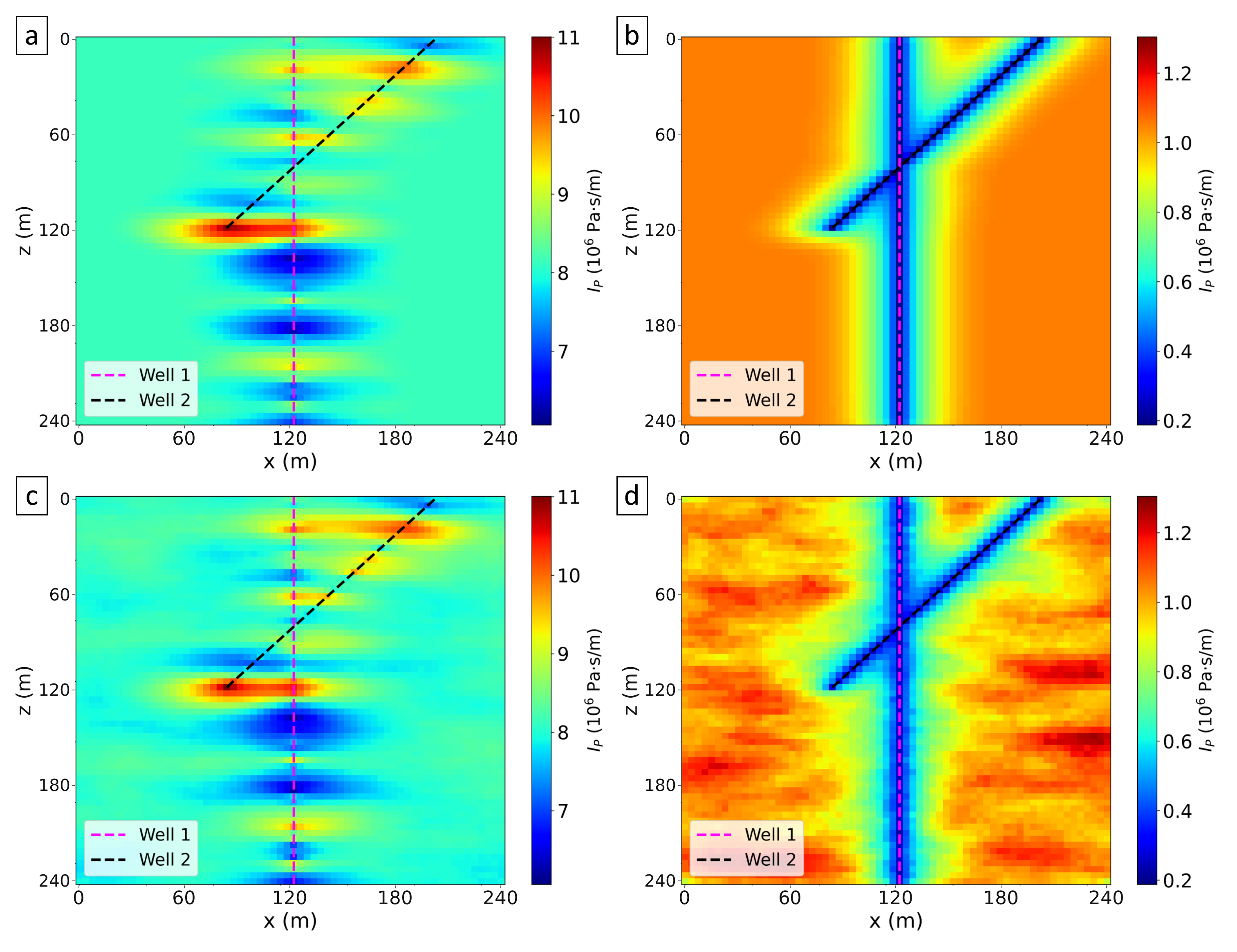}
\caption{Comparison of the analytical and sampled posterior statistics for the linear conditioning problem. (a) Analytical posterior mean and (b) standard deviation. (c) Estimated posterior mean and (d) standard deviation estimated from 500 conditional samples. The magenta and black dashed lines indicate the locations of Well~1 and Well~2, respectively.}
\label{fig:mean and std of Ip for linear case}
\end{figure}

Figure~\ref{fig:mean and std of Ip for linear case} compares the analytical posterior mean and standard deviation (Eqs.~\ref{Eq: postmean} and~\ref{Eq: postcov}, respectively) with those estimated from the conditional samples. The sampled posterior mean (Figure~\ref{fig:mean and std of Ip for linear case}(c)) closely agrees with the analytical mean (Figure~\ref{fig:mean and std of Ip for linear case}(a)). The estimated standard deviation (Figure~\ref{fig:mean and std of Ip for linear case}(d)) also captures the main patterns and magnitudes of the analytical solution (Figure~\ref{fig:mean and std of Ip for linear case}(b)). Compared with the analytical solution, the estimated mean and standard deviation are more heterogeneous, exhibiting local variations in the weakly constrained regions. Along Well~1, the RMSEs between the sampled and analytical posterior mean and standard deviation are $0.12\times10^{6}$~Pa$\cdot$s/m and $0.07\times10^{6}$~Pa$\cdot$s/m, respectively.

\begin{figure}
    \centering
    \includegraphics[width=0.8\linewidth]{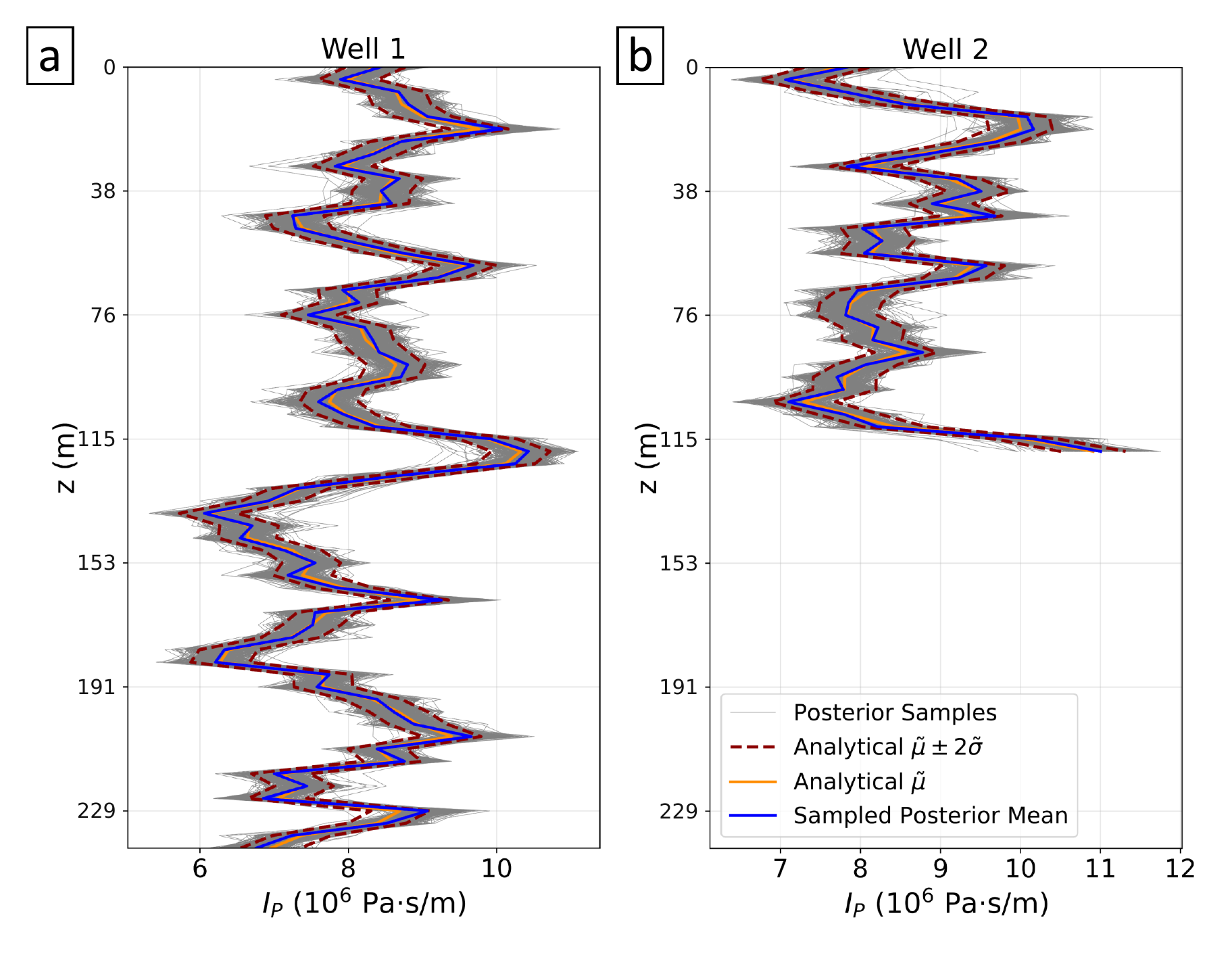}
    \caption{Comparison of the sampled and analytical posterior statistics at the two conditioning wells. The posterior realizations, sampled posterior mean, analytical posterior mean, and analytical $\mu \pm 2 \sigma$ interval are shown for (a) Well 1 and (b) Well 2.}
    \label{fig:well_posterior_comparison}
\end{figure}

Figure~\ref{fig:well_posterior_comparison} compares the 500 posterior impedance realizations with the corresponding analytical posterior distribution at the two conditioning wells. 
Along both wells, the sampled posterior mean generally follows the analytical mean, indicating overall good agreement. Most of the predictions lie within or close to the analytical $\tilde{\mu}\pm2\tilde{\sigma}$ interval. Occasional excursions beyond this interval indicate that the sampled posterior is locally more dispersed than the analytical posterior.

\begin{figure}
    \centering
    \includegraphics[width=0.8\linewidth]{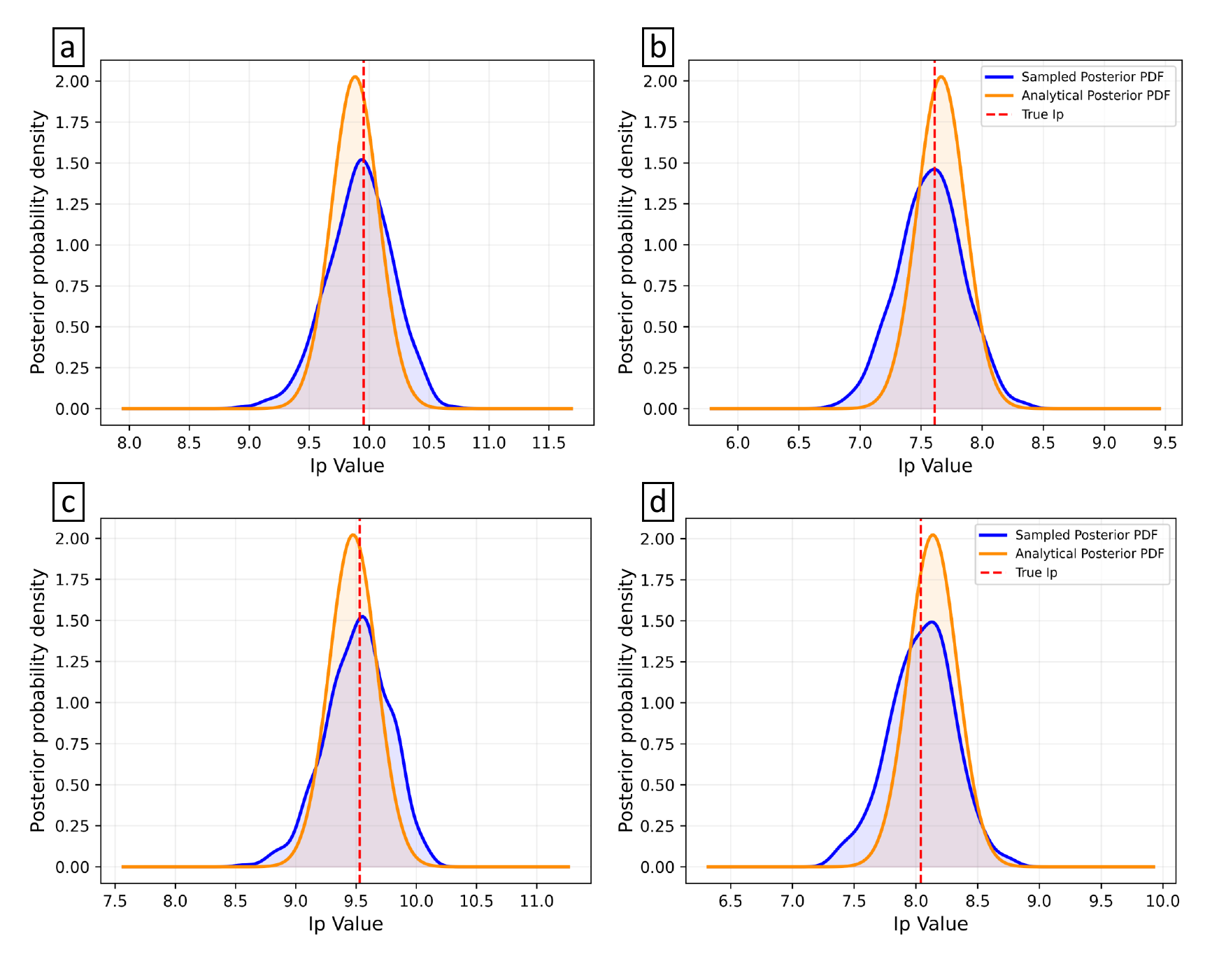}
    \caption{Comparison of the estimated and analytical posterior impedance distributions at four representative locations along the conditioning wells: depths  (a)  115~m and (b) 191~m along Well~1, and depth (c) 38~m and (d) 57~m along Well~2. The blue curves show the posterior densities estimated from the conditional samples using KDE, the orange curves show the analytical posterior densities, and the red dashed lines indicate the reference impedance values. $I_p$ values are in $10^{6}$ Pa·s/m.}
    \label{fig:KDE}
\end{figure}

To further assess the local agreement, Figure~\ref{fig:KDE} compares the marginal posterior pdfs estimated using KDE with the corresponding analytical solution at four representative locations along the two conditioning wells. At all four locations, the sampled distributions approximately retain the Gaussian form of the analytical posteriors and show substantial overlap. The reference impedance values lie within regions of high posterior density, while the sampled and analytical modes exhibit small offsets at some locations. The sampled distributions are generally broader than their analytical counterparts, indicating a moderate overestimation of the local posterior uncertainty. 

\begin{figure}
    \centering
    \includegraphics[width=1\linewidth]{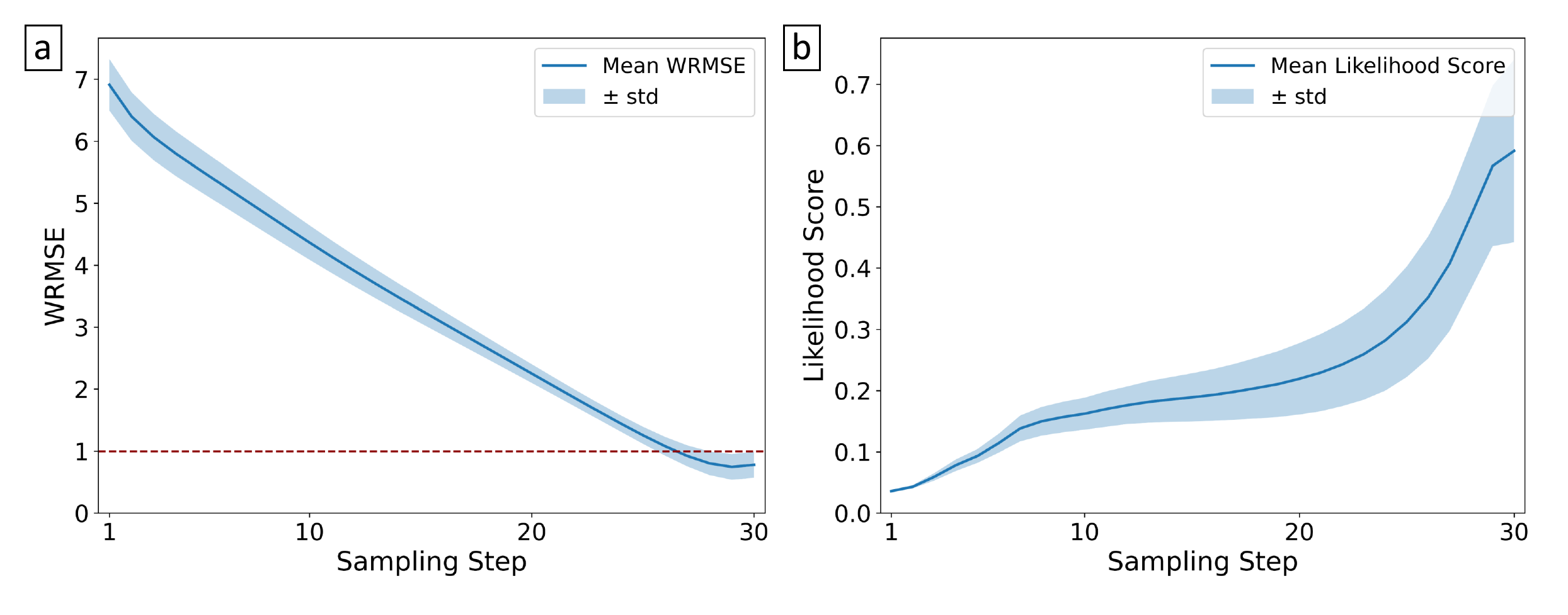}
    \caption{Evolution of the mean WRMSE and likelihood score during the conditional flow-map sampling process under linear conditioning involving borehole data. The shaded regions denote $\pm 1$ standard deviation estimated from 100 posterior realizations.}
    \label{fig:wrmse}
\end{figure}

Figure \ref{fig:wrmse} illustrates the evolution of the mean WRMSE and likelihood score magnitudes across 500 posterior realizations as a function of the reverse sampling steps. As the conditional flow map sampling process progresses from step 1 to step 30, the mean WRMSE decreases progressively from approximately 7 to slightly below 1.
Meanwhile, the mean likelihood score magnitude generally increases, with a more pronounced increase during the final sampling steps. The variability among realizations also increases at the later stages, indicating greater realization-to-realization variation in the strength of the likelihood score as the samples approach the conditioning observations. Despite this increased variability in the likelihood score, the WRMSE remains comparatively concentrated across the posterior realizations, indicating a rather consistent data-fitting behavior among the generated samples.

Table~\ref{tab:linear_metrics} compares the quantitative results obtained using different numbers of sampling steps. 
The 30 step configuration yields a WRMSE of $0.780\pm0.210$, which is the closest to the ideal value of unity, and its $\mathrm{RMSE}_{\mu}$ of 0.120 is the lowest one. It also attains the lowest $\mathrm{RMSE}_{\log S}$ of 0.296, jointly with the 20-step configuration. Increasing the number of sampling steps does not consistently improve the results. Although the 100-step configuration achieves the lowest $\mathrm{RMSE}_{\Sigma}$ of 0.057, it produces the largest $\mathrm{RMSE}_{\mu}$ of 0.168, the highest $\mathrm{RMSE}_{\log S}$ of 0.312, and a WRMSE farther from unity. The 50-step configuration likewise provides no overall improvement over the 30-step configuration. Based on this, 30 sampling steps appears to be a suitable choice for the linear conditioning example.
\begin{table}
    \centering
     \caption{Quantitative comparison of the sampling performance using different numbers of sampling steps for the linear conditioning case.}
    \begin{tabular}{ccccc}
    \hline
         Steps & WRMSE & RMSE$_\mu$ &  RMSE$_\Sigma$ & RMSE$_\text{logS}$ \\
         \hline
         20& 0.776 $\pm$ 0.146& 0.129  & 0.059  & 0.296 \\
         30& 0.780 $\pm$ 0.210 & 0.120  &0.065  &0.296 \\
         50& 0.733 $\pm$ 0.163 & 0.130  &0.060  &0.298 \\
         100&0.700 $\pm$ 0.050 & 0.168  & 0.057  &0.312 \\
         \hline
    \end{tabular}
    \label{tab:linear_metrics}
\end{table}

\subsubsection{Seismic inversion results}
To evaluate the proposed framework for nonlinear inversion, the seismic data are used as conditioning information during posterior sampling. Unless otherwise specified, all results presented in this section are obtained using 100 sampling steps. The reported statistics are computed from 500 independent posterior samples.

\begin{figure}
\centering
\includegraphics[width=1\textwidth]{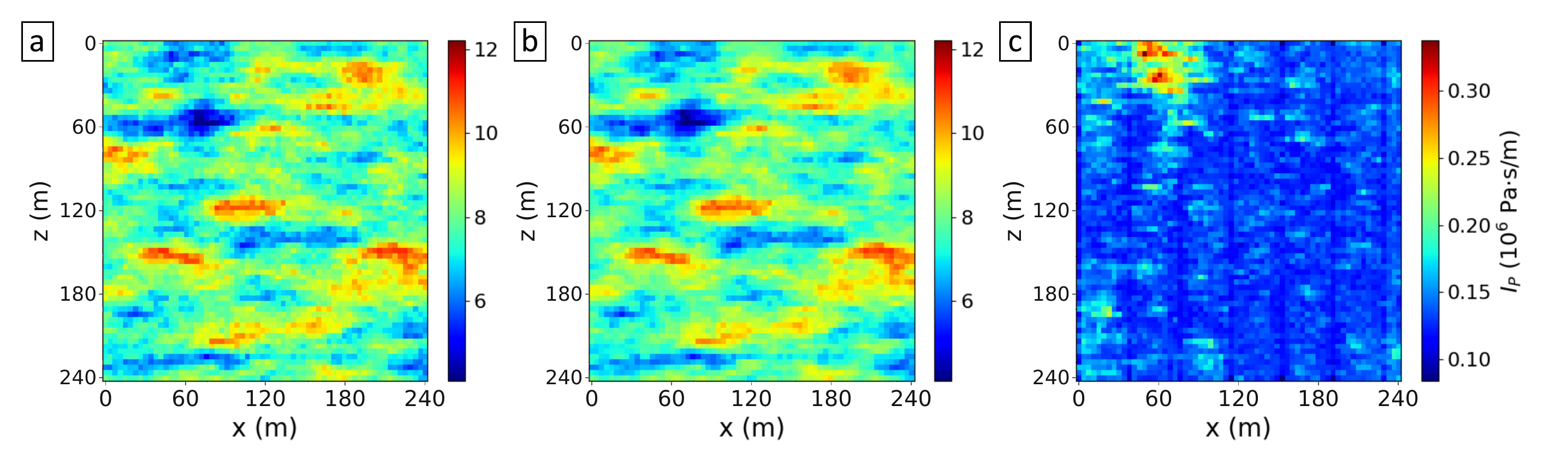}
\caption{Comparison of the reference impedance and posterior statistics for the nonlinear conditioning problem. (a) Reference impedance section. (b) Posterior mean estimated from 500 posterior realizations. (c) Posterior standard deviation estimated from 500 posterior realizations.}
\label{fig:mean and std of ip for nonlinear case}
\end{figure}

Although only seven seismic traces were used (Figure~\ref{fig:test model}(c)), the posterior mean (Fig.~\ref{fig:mean and std of ip for nonlinear case}b) recovers the main spatial distribution of the reference impedance, including the major impedance contrasts and lateral structural variations. This indicates that the learned geological prior, together with the sparse seismic constraints, enables information to propagate beyond the observed trace locations. The estimated standard deviation (Fig.~\ref{fig:mean and std of ip for nonlinear case}c) is relatively low over most of the model but exhibits locally elevated values, particularly in regions that are less constrained by the sparse observations. 

\begin{figure}
    \centering
    \includegraphics[width=\textwidth]{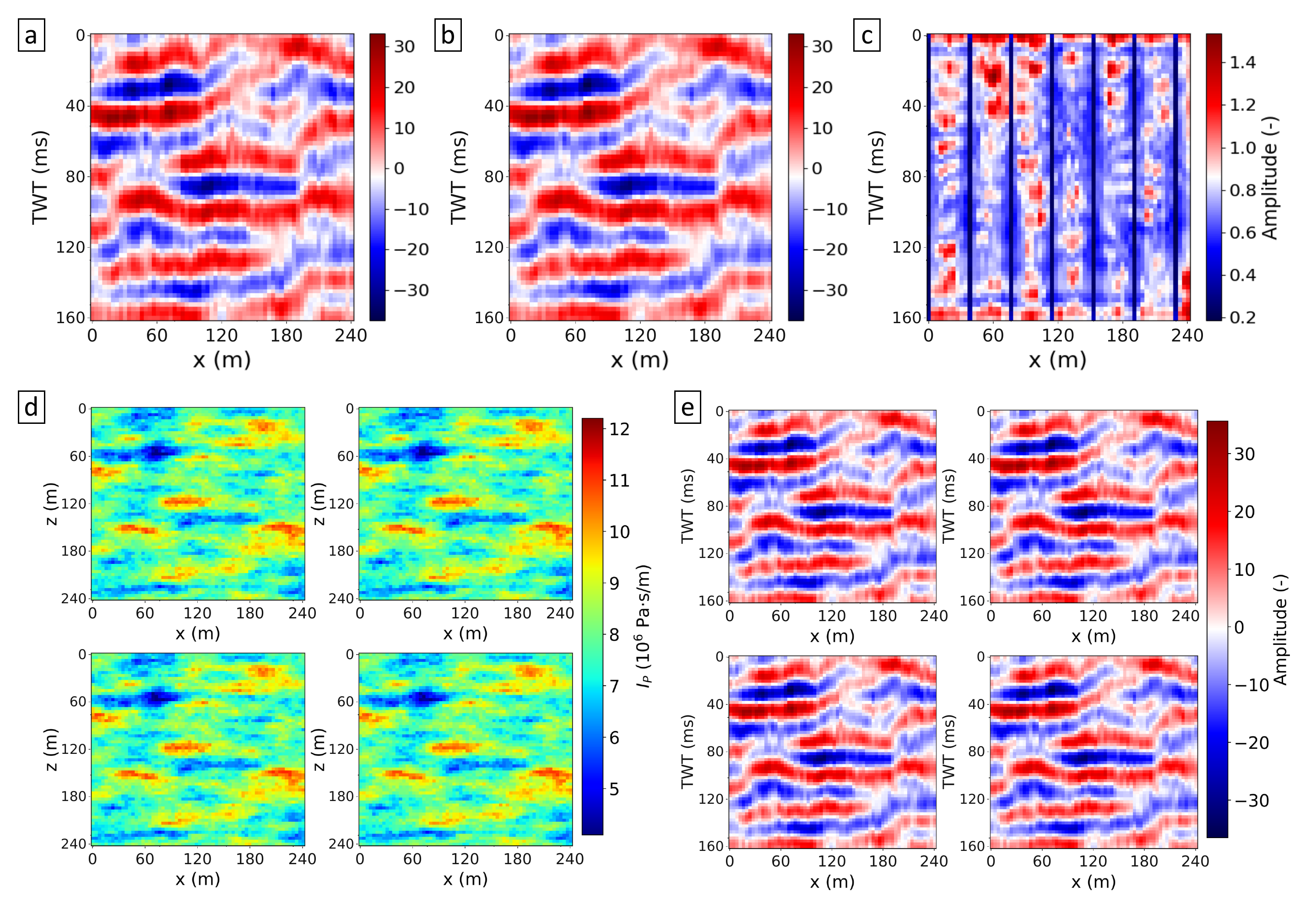}
    \caption{Results for the nonlinear conditioning problem. (a) Reference seismic section. (b) Mean and (c) standard deviation of the predicted synthetic seismic sections estimated from 100 posterior realizations. (d) Representative posterior impedance realizations and (e) their corresponding synthetic seismic sections.}
    \label{fig:nonlinear_posterior_results}
\end{figure}

Figure~\ref{fig:nonlinear_posterior_results}(a)-(c) presents the reference synthetic seismic section together with the mean and standard deviation of the predicted seismic responses. The mean response reproduces the principal reflection patterns of the reference section, including at locations not used for conditioning. At the seven observed trace locations, the vertical bands of low standard deviation indicate that the posterior realizations consistently satisfy the seismic constraints. The variability is larger between the observed traces. 

Figure~\ref{fig:nonlinear_posterior_results}(d)-(e) show four representative posterior impedance realizations and their corresponding synthetic seismic sections. The four impedance realizations consistently reproduce the spatial features of the reference model, while exhibiting small-scale differences in terms of local details. Their corresponding synthetic seismic sections also show a high degree of consistency with the observed seismic data. 

\begin{figure}
\centering
\includegraphics[width=1\textwidth]{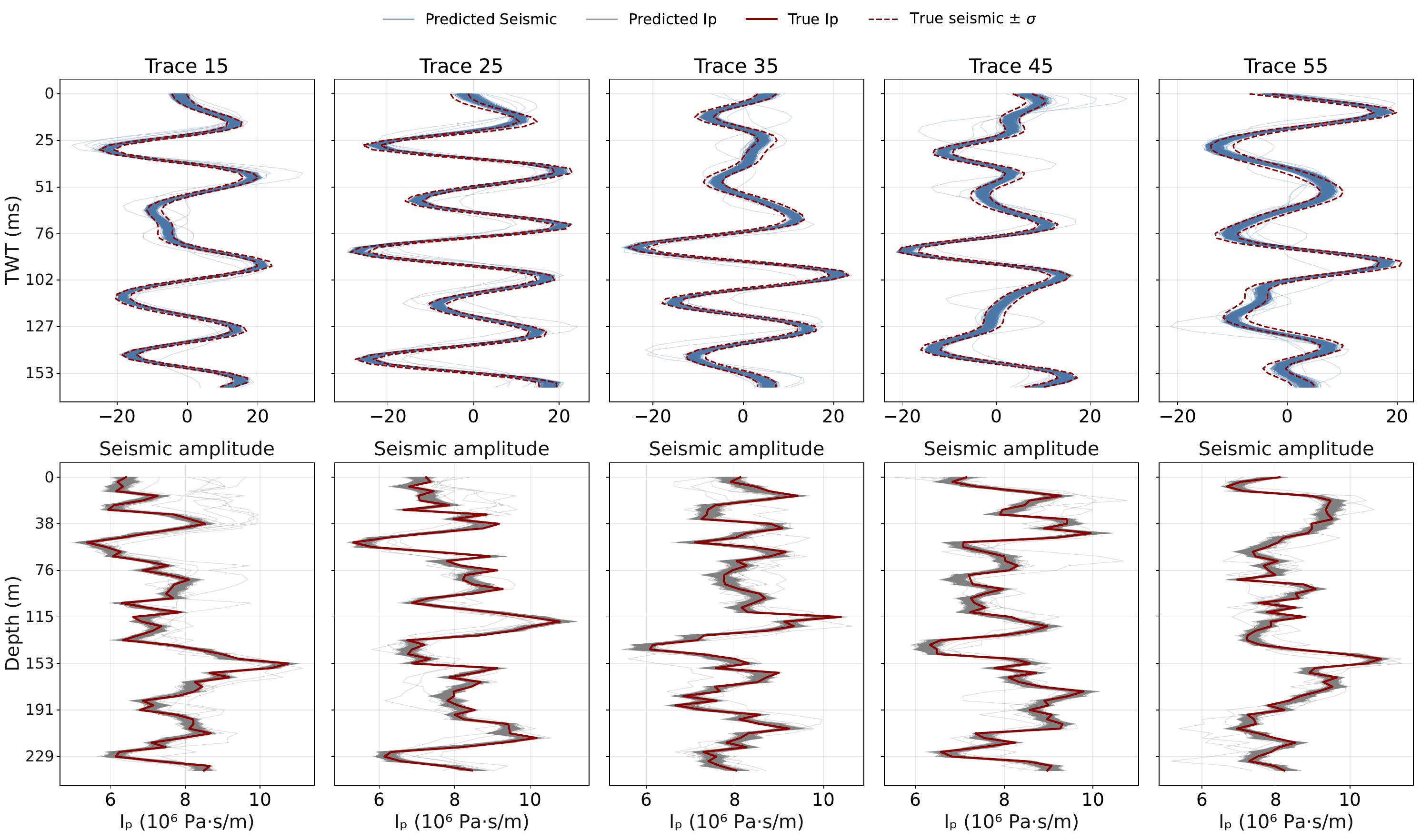}
\caption{Comparison of 500 sampled single-trace predictions obtained using 100 sampling steps at five representative unobserved vertical profiles. The first row shows the synthetic seismic traces computed from the sampled impedance models (light blue). The red dashed lines indicate the reference seismic amplitudes plus and minus one assumed observation noise standard deviation ($\sigma_d=2$). The second row shows the sampled impedance traces (gray) and the reference impedance traces (solid red).}
\label{fig:signal trace 100steps}
\end{figure}

Figure~\ref{fig:signal trace 100steps} presents 500 posterior realizations at five representative vertical profiles that were not used as conditioning data. The predicted seismic traces are concentrated around the reference responses, whereas the impedance realizations retain greater variability while reproducing the main impedance variations. This contrast reflects the non-uniqueness of seismic inversion, whereby different impedance realizations can produce similar seismic responses.

\begin{figure}
\centering
\includegraphics[width=1\textwidth]{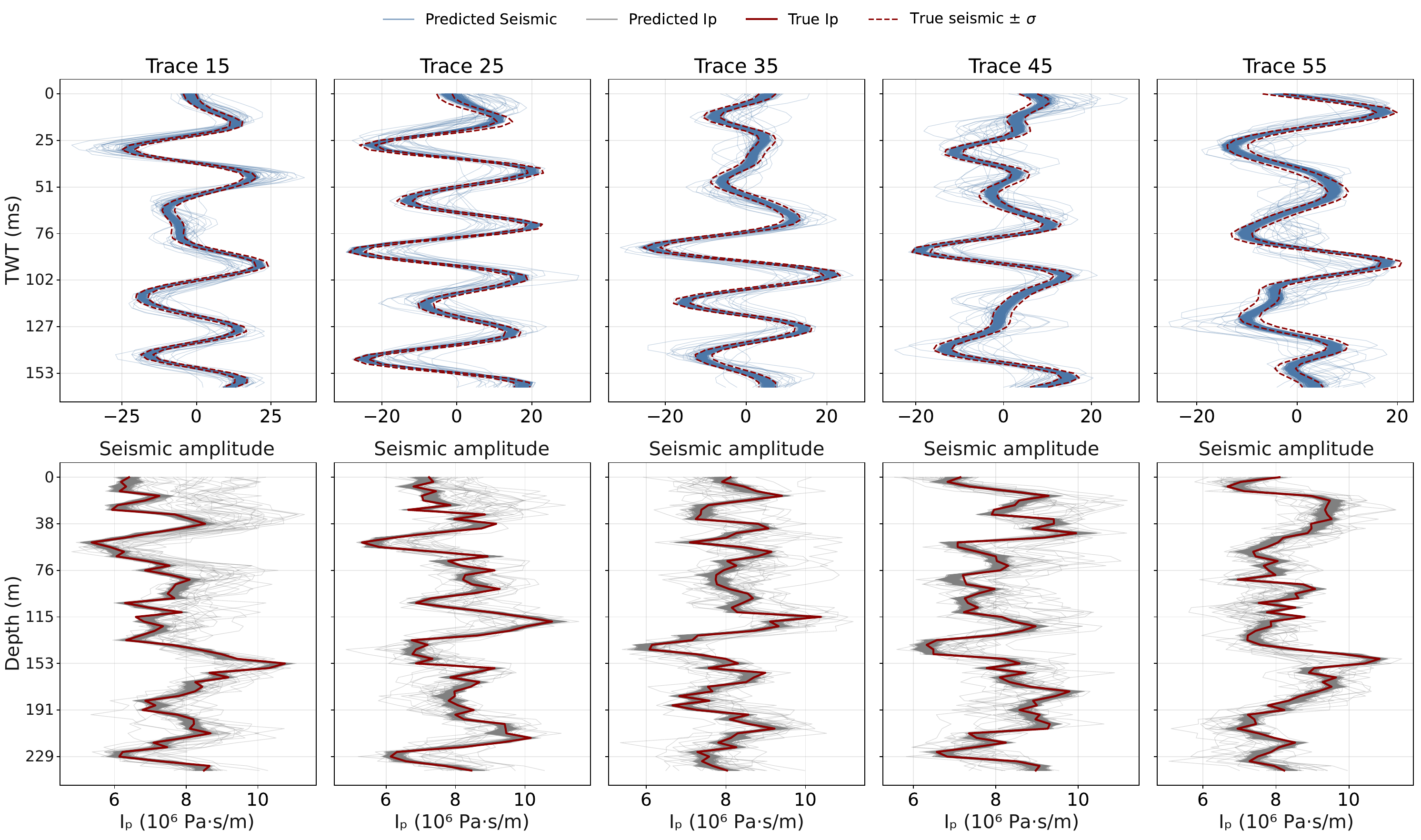}
\caption{Comparison of 500 sampled single-trace predictions obtained using 50 sampling steps at five representative unobserved vertical profiles.The first row shows the synthetic seismic traces computed from the sampled impedance models (light blue). The red dashed lines indicate the reference seismic amplitudes plus and minus one assumed observation noise standard deviation ($\sigma_d=2$). The second row shows the sampled impedance traces (gray) and the reference impedance traces (solid red).}
\label{fig:signal trace 50steps}
\end{figure}

For comparison, Figure~\ref{fig:signal trace 50steps} presents the corresponding results obtained using 50 sampling steps only. The main seismic and impedance variations are also recovered, but the posterior realizations generally exhibit a broader spread around the reference traces and the reference impedance model than those obtained using 100 steps. 


\begin{figure}
    \centering
\includegraphics[width=1\textwidth]{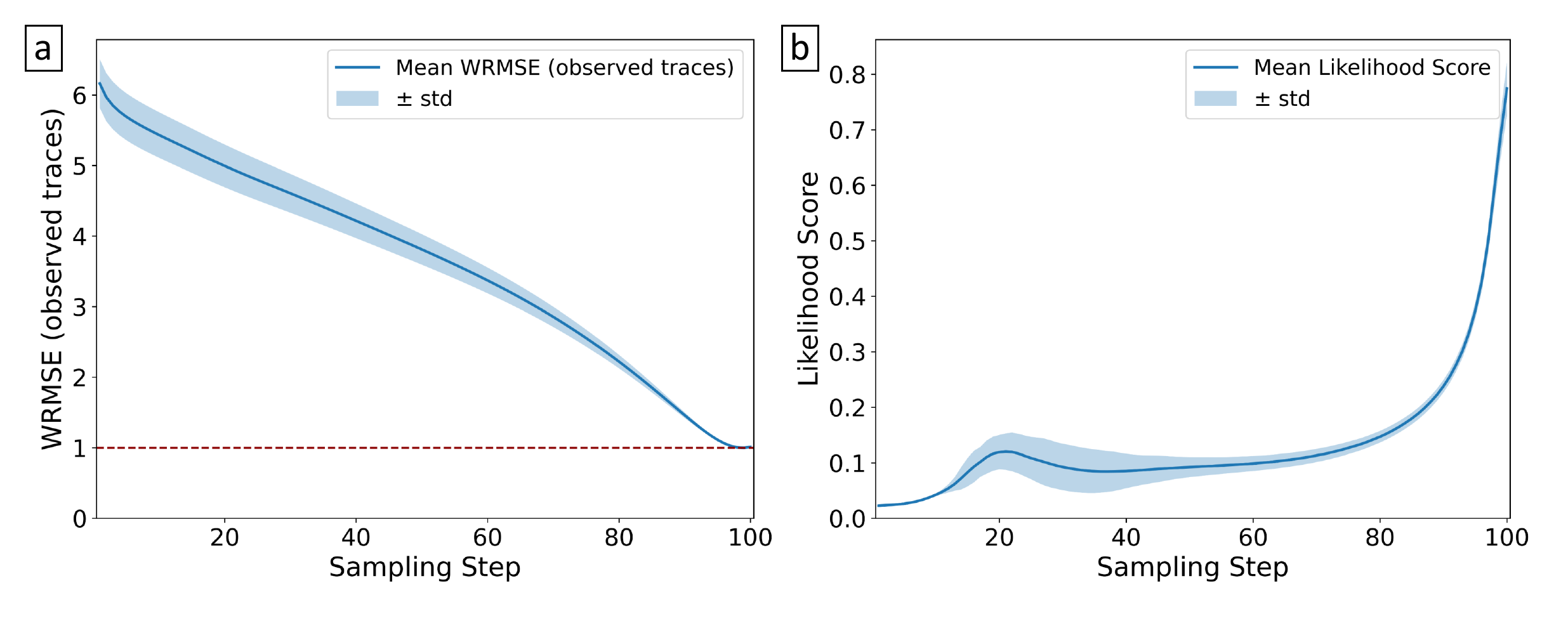}
    \caption{Evolution of (a) the WRMSE evaluated for the observed seismic traces and (b) the likelihood-guidance magnitude over 100 steps of nonlinear inversion. The solid curves and shaded regions denote the mean and one standard deviation, respectively, estimated from 500 posterior sampling trajectories. The red dashed line in (a) indicates the ideal WRMSE value of unity.}
    \label{fig:wrmse_nonlinear}
\end{figure}

Figure~\ref{fig:wrmse_nonlinear} shows the evolution of the WRMSE and likelihood-score magnitude over 100 sampling steps for the nonlinear conditioning problem. The solid curves and shaded regions represent the mean and one standard deviation, respectively, estimated from 500 posterior sampling trajectories.
As shown in Figure~\ref{fig:wrmse_nonlinear}(a), the mean WRMSE evaluated at the observed seismic traces decreases smoothly from above 6 at the beginning to approximately 1 at the last sampling step. The final WRMSE close to unity indicates that the seismic residuals are consistent with the observational noise. Moreover, the progressively narrowing uncertainty band indicates decreasing variability in the data misfit among the posterior trajectories.
Figure~\ref{fig:wrmse_nonlinear}(b) shows that the likelihood-score magnitude remains relatively small during the early sampling stage, reaches a local maximum at approximately Step 20, and then decreases slightly before increasing progressively. A pronounced increase is observed near the endpoint. As the uncertainty of the one-step endpoint prediction decreases, the likelihood term exerts a stronger influence on the sampling updates. 

Table~\ref{tab:nonlinear_metrics} compares the nonlinear conditional sampling results obtained using different numbers of sampling steps. The 100-step configuration achieves a WRMSE of $1.011\pm0.008$, which is closest to the ideal value of unity, together with the highest SSIM of $0.965\pm0.030$ and the lowest LogS of $-0.502$. Although the WRMSE values remain close to unity for all configurations, SSIM generally increases and LogS decreases as the number of sampling steps increases. These results indicate that additional sampling steps improve the structural and probabilistic agreement in this experiment. The decreasing standard deviations of the WRMSE and SSIM values when using a larger number of sampling steps suggest a more stable process with fewer outliers corresponding to low-quality predictions and that in practical applications might be removed prior to further analysis. Therefore, 100 sampling steps are adopted for the nonlinear conditioning experiments. The trace-level comparisons in Figure~\ref{fig:signal trace 100steps} and Figure~\ref{fig:signal trace 50steps} provide additional qualitative support for this selection. 

\begin{table}
    \centering
    \caption{Quantitative comparison of nonlinear conditional sampling using different numbers of sampling steps. The WRMSE and SSIM values are averaged over 500 posterior samples, while LogS is calculated from the posterior density estimated using the same samples.}
    \begin{tabular}{cccccc}
     \hline
         Steps &  WRMSE & SSIM  & LogS  & \\
          \hline
         20 & 1.022 $\pm$ 0.017 & 0.889 $\pm$ 0.167 & 0.051 & \\
         30 & 1.027 $\pm$ 0.013 & 0.936 $\pm$ 0.116 & -0.234 & \\
         50 & 1.022 $\pm$ 0.012 &  0.951 $\pm$ 0.081 & -0.384 & \\
         100 & \textbf{1.011 $\pm$ 0.008} & \textbf{0.965 $\pm$ 0.030} & \textbf{-0.502} & \\
          \hline
    \end{tabular}
    \label{tab:nonlinear_metrics}
\end{table}

\section{Discussion}
\subsection{Computational Efficiency}
The average wall-clock time per posterior realization was measured over 500 independent runs. Across the configurations considered, the time per sampling step ranged from approximately 0.25 to 0.35~s, calculated by dividing the time per realization by the number of sampling steps. The number of sampling steps considered is a trade-off between computational cost and posterior accuracy. For the linear case, 30 steps provide the WRMSE closest to unity and the lowest posterior-mean error (Table~\ref{tab:linear_metrics}), while requiring 8.25~s per realization. Increasing the number of steps to 100 increases the sampling time without a clear improvement in the performance metrics. For the nonlinear case, the quantitative results in Table~\ref{tab:nonlinear_metrics} show that 100 steps yield the WRMSE closest to unity, the highest SSIM, and the lowest LogS. The corresponding time is 22.36~s per realization, compared with 14.19~s for 50 steps and 10.88~s for 30 steps. The single-trace comparisons in Figure~\ref{fig:signal trace 100steps} and Figure~\ref{fig:signal trace 50steps} also show a generally tighter concentration of the 100-step predictions around the reference traces. 

\subsection{Comparison with analytical solution}
The analytical solutions for the unconditional and linear inversion cases provide reference solutions for evaluating the accuracy of the proposed method (Figure~\ref{fig:mean and std of Ip for linear case}). In addition, the analytical velocity fields at different times can be used to assess the quality of the flow map network. The network-predicted and analytical trajectories were initialized using the same initial noise vector but were evolved independently. At each step, the analytical velocity for the unconditional case was calculated using Eq.~\ref{BLAS}, and the next analytical state was obtained through forward ODE integration. The predicted trajectory was evolved in the same manner using the velocity estimated by the network. This procedure was repeated until the terminal time was reached.
\begin{figure}
\centering
\includegraphics[width=1\textwidth]{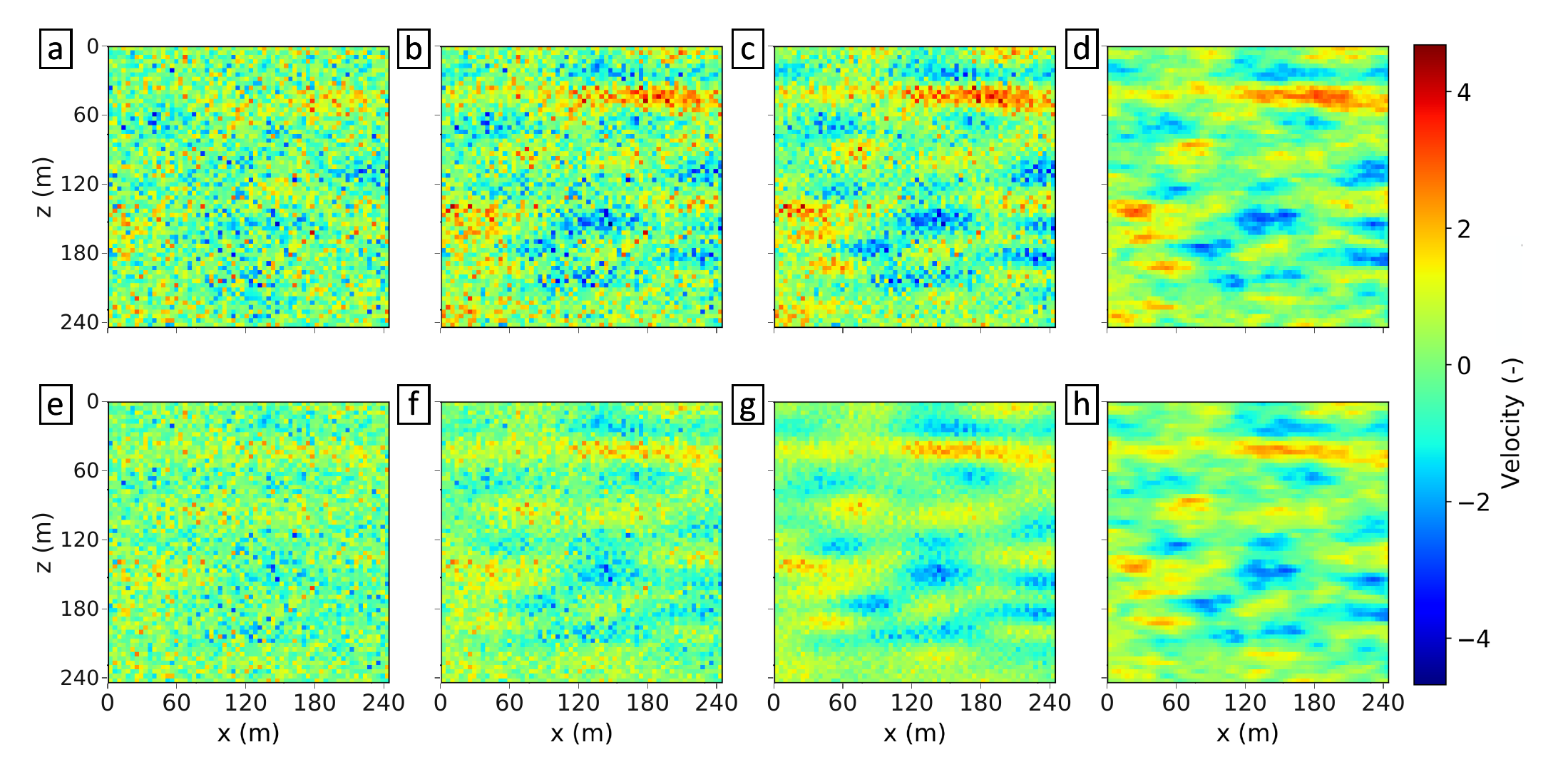}
\caption{Spatial comparison of the predicted and analytical flow-map velocity fields for one unconditional realization. (a)-(d) Predicted velocity fields at sampling indices 0, 10, 20, and 28, respectively; (e)-(h) the corresponding analytical velocity fields at the same indices. All panels share the same color scale. The velocities are dimensionless, as both the impedance states and generative time are expressed in normalized coordinates.}
\label{fig:analytical_bt}
\end{figure}
Figure~\ref{fig:analytical_bt} compares the spatial distributions of the predicted and analytical velocities at Steps 5, 10, 20, and 30 of a representative unconditional sampling run. At Step 5, the two fields exhibit similar small scale spatial variations. At Steps 10 and 20, the predicted velocity retains the main spatial patterns of the analytical result but shows stronger local fluctuations and amplitude differences. At Step 30, the main positive and negative structures remain similar, although local discrepancies are present. These results indicate that the predicted trajectory reproduces the principal spatial evolution of the velocity field without matching it exactly.

\begin{figure}
\centering
\includegraphics[width=1\textwidth]{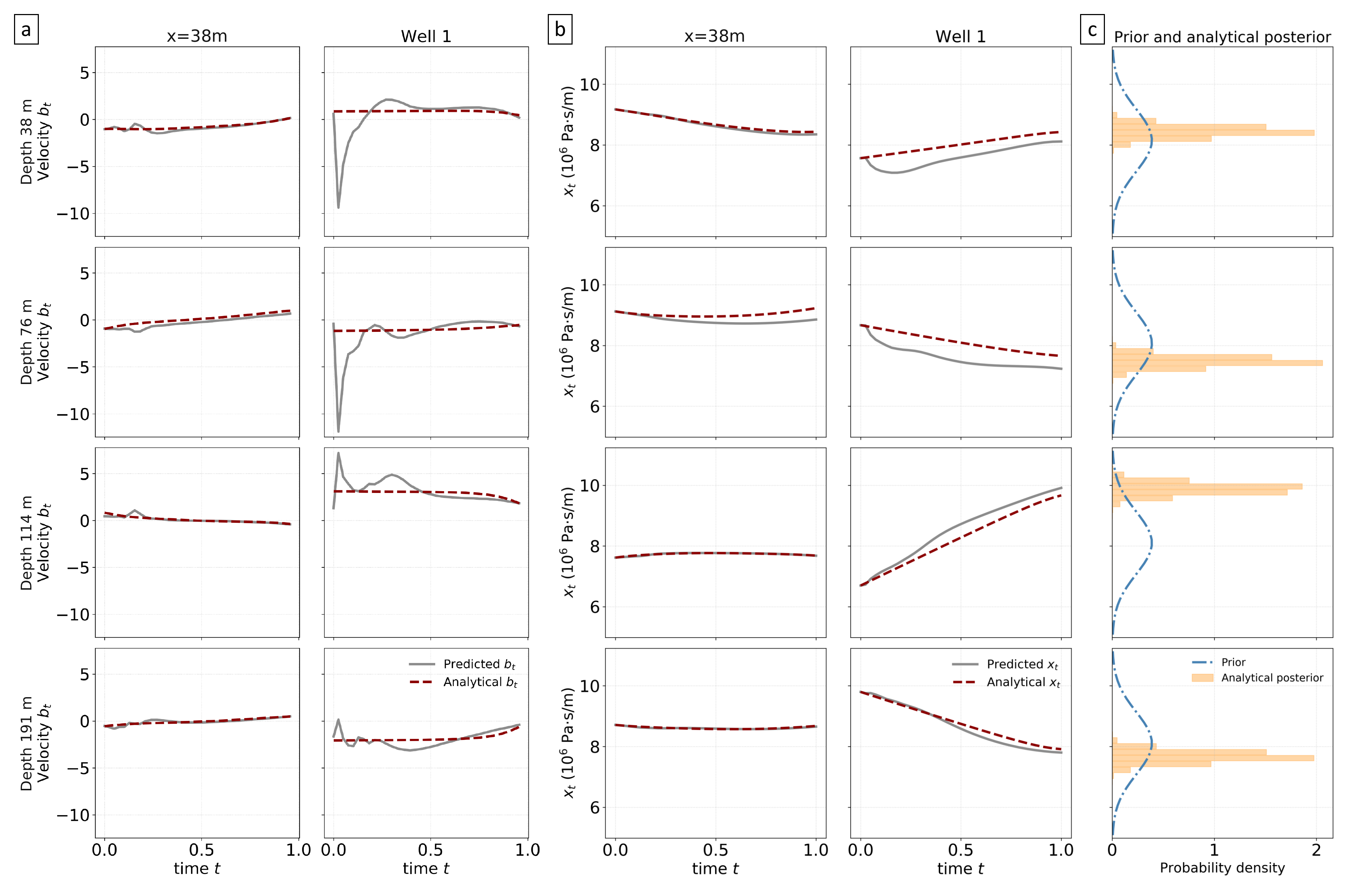}
\caption{Trajectory-wise comparison with the analytical solution for the linear conditioning problem using 30 sampling steps. (a) Predicted and analytical conditional flow velocities at $x=38$ m and Well 1 located at $x=122$ m. (b) Corresponding impedance-state trajectories. (c) Analytical marginal posterior distributions at Well 1. The rows correspond to depths of 38, 76, 114, and 191 m. Results in (a) and (b) are shown for one posterior realization.}
\label{fig:analytical_trajectory}
\end{figure}

For the linear inverse problem, the analytical conditional velocities were calculated using Eq.~\ref{BLAS_POST}, and the corresponding state trajectory was propagated through the ODE. The predicted and analytical trajectories were initialized from the same noise realization and subsequently evolved independently. Figure~\ref{fig:analytical_trajectory} compares the evolution of velocity (Figure~\ref{fig:analytical_trajectory}(a) and corresponding impedance values (Figure~\ref{fig:analytical_trajectory}(b) at four common depths along $x=38$ m, and along the conditioning well. 

The location $x=38$ m is not directly constrained by the well observations, and its sampling trajectory is therefore similar to the unconditional case. As shown in Figure~\ref{fig:analytical_trajectory}(a), the predicted flow velocities are generally consistent with the analytical velocities, although small deviations occur at some time steps. Similar agreement is observed between the predicted and analytical impedance trajectories in Figure~\ref{fig:analytical_trajectory}(b). Moreover, the terminal impedance values are located within the main support of the corresponding analytical posterior distributions shown in Figure~\ref{fig:analytical_trajectory}(c).

At Well 1, the trajectories are strongly influenced by the likelihood score. Larger differences between the predicted and analytical velocities are observed, particularly during the early sampling stage. Nevertheless, the predicted impedance states generally evolve similarly as the analytical conditional trajectories, although deviations remain at some depths. Exact agreement between individual trajectories is not strictly required because different transport paths can represent the same terminal posterior distribution, but it is clear from these results that our proposed method with the present trained flow map network only offers an approximation. 
\subsection{Challenges and prospects}
The accuracy of the likelihood score depends on how well the error model represents one-step prediction model errors. In the present formulation, the mean (Eq.~\ref{Eq:error_mean}) and covariance (Eq.~\ref{Eq:error_covariance}) are estimated offline using unconditional sampling as functions of generative time. Their applicability to trajectories modified by conditioning requires further evaluation. For more complex geologically-realistic priors, the underlying assumption of a Gaussian error model will be less accurate. For nonlinear observations, propagating the error model through the Jacobian also introduces errors, particularly when prediction errors are large. These issues are prominent at early generative times, when errors can be amplified by the likelihood score. Future work could investigate state-dependent error estimates, damping or clipping of the guidance offered by the likelihood score at early times. It would also be interesting to investigate other stochastic interpolants (Eq.~\ref{SI}) that might lead to more favorable early-time behavior than the linear interpolation form used herein. Our limited testing with alternative strategies for sampling the time pairs used to train the flow map network (Figure~\ref{fig:time_pair_distribution}) suggest that further improvements are possible (Figure~\ref{fig:error_model}(c)). 

\section{Conclusions}

We adapted CDPS \citep{MieleLinde2026}, originally formulated for score-based diffusion models, to the flow map setting seeking to achieve faster approximate posterior inference from geophysical data. The method combines a pretrained flow map building on stochastic interpolants with a likelihood score that accounts for the mean and covariance of one-step endpoint prediction errors. The sampling time pairs used for training support both successive sampling updates and direct predictions of the impedance model at $t=1$. The same unconditional pre-trained deep generative model can be used for conditioning on well-log or seismic observations without any retraining. Experiments on geostatistical acoustic impedance fields demonstrated the method's ability to incorporate linear and nonlinear observations. For linear conditioning, the sampled posterior mean agreed closely with the analytical mean, and the posterior standard deviation reproduced the main spatial patterns, with local discrepancies. For nonlinear seismic conditioning, the posterior mean recovered the principal impedance structures, while the conditional realizations produced seismic responses consistent with the observational noise. The inferred acoustic impedances agreed well with the reference model while capturing uncertainty.  Their variability illustrated the non-uniqueness of the inversion and provided spatially varying uncertainty estimates. Comparison of the results on analytical solutions support the use of flow maps for approximate posterior inference, while highlighting the need to improve uncertainty estimation and control error amplification at early generative times. The demonstrations of CDPS considered by \citep{MieleLinde2026} were based on 1000 sampling steps, while the present flow map implementation obtains high-quality results with only 30 and 100 sampling steps for linear and non-linear inversion cases, respectively.

\newpage

\textbf{Code availability section}

Contact: zhoulin\_geo@126.com

Program language: Python 3.8

The source codes are available for downloading at the link:
https://github.com/llinzhou/FMM\_CDPS

\appendix
\section{Network architecture}
The flow map $\textbf{X}_{s,t}(\textbf{x}_s)$ is parameterized by a time-conditioned UNet $\phi_{\theta}(\mathbf{x}_s,s,t)$. The network takes the current state $\mathbf{x}_s\in\mathbb{R}^{1\times64\times64}$ and the starting and target times $(s,t)$ as inputs and produces a single-channel output with the same spatial dimensions.

The starting and target times are independently encoded using 64 dimensional sinusoidal embeddings. Each embedding is mapped to 256 dimensions using a two-layer multilayer perceptron. The two embeddings are then concatenated and fused into a 256 dimensional representation, which is provided to every residual block. Each residual block contains two $3\times3$ convolutional layers with group normalization and SiLU activations. The fused time embedding is projected into scale and shift parameters and applied to the normalized features in the first convolutional block. 
\begin{table}
\centering
\caption{Architecture of the time-conditioned UNet used to parameterize
the flow map. Spatial dimensions correspond to the $64\times64$ impedance
models used in this study.}
\label{tab:fmm_network}
\begin{tabular}{lcccc}
\hline
Stage & Resolution & Channels & Main operations & Attention \\
\hline
Input& $64\times64$& $1\rightarrow64$& $7\times7$ convolution& -- \\

Encoder 1& $64\times64$& $64\rightarrow64$& Two ResBlocks + downsampling& Linear \\

Encoder 2& $32\times32$& $64\rightarrow128$& Two ResBlocks + downsampling& Linear \\

Encoder 3& $16\times16$& $128\rightarrow256$& Two ResBlocks + downsampling& Linear \\

Encoder 4& $8\times8$& $256\rightarrow512$& Two ResBlocks + $3\times3$ convolution& Full \\

Bottleneck& $8\times8$& 512& Two ResBlocks& -- \\

Decoder 1& $8\times8$& $512\rightarrow256$& Two ResBlocks + upsampling& Full \\

Decoder 2& $16\times16$& $256\rightarrow128$& Two ResBlocks + upsampling& Linear \\

Decoder 3& $32\times32$& $128\rightarrow64$& Two ResBlocks + upsampling& Linear \\

Decoder 4& $64\times64$& $64\rightarrow64$& Two ResBlocks + $3\times3$ convolution& Linear \\

Output& $64\times64$& $128\rightarrow64\rightarrow1$& ResBlock + $1\times1$ convolution& -- \\
\hline
\end{tabular}
\end{table}

The UNet contains four encoder stages, a bottleneck, and four decoder stages. Each encoder and decoder stage contains two residual blocks and one attention module. Linear attention is used at the higher spatial resolutions to reduce computational cost, while full self-attention is used at the lowest resolution to capture global spatial dependencies. Both attention modules use four heads with a feature dimension of 32 per head and are implemented with residual connections. Encoder features are transferred to the corresponding decoder stages through skip connections. The network configuration is summarized in Table~\ref{tab:fmm_network}.

\bibliographystyle{cas-model2-names}
\bibliography{bibliography_checked} 

@inproceedings{albergo2023stochastic,
    title={Building Normalizing Flows with Stochastic Interpolants},
    author={Michael Samuel Albergo and Eric Vanden-Eijnden},
    booktitle={The Eleventh International Conference on Learning Representations },
    year={2023},
    urls={https://openreview.net/forum?id=li7qeBbCR1t}
}

@inproceedings{
    ahamed2026preconditionedflowmatching,
    title={Preconditioned Flow Matching},
    author={Shadab Ahamed and Eshed Gal and Md Shahriar Rahim Siddiqui and Simon Ghyselincks and Moshe Eliasof and Eldad Haber},
    booktitle={The Fortieth Annual Conference on Neural Information Processing Systems},
    year={2026},
    urls={https://openreview.net/forum?id=H9J2nlJCjx}
}

@article{LeCun,
    author={LeCun, Yann and Bengio, Yoshua and Hinton, Geoffrey},
    title =  {Deep learning},
    year={2015},
    journal =  {Nature},
    volume =  {521},
    pages =  {436--444},
    doi={10.1038/nature14539}
}

@inproceedings{albergo2024stochasticinterpolantscouplings,
author = {Albergo, Michael S. and Goldstein, Mark and Boffi, Nicholas M. and Ranganath, Rajesh and Vanden-Eijnden, Eric},
title = {Stochastic interpolants with data-dependent couplings},
year = {2024},
booktitle = {Proceedings of the 41st International Conference on Machine Learning},
location = {Vienna, Austria},
series={Proceedings of Machine Learning Research},
volume={235},
pages={921--937},
publisher={PMLR},
  urls={https://proceedings.mlr.press/v235/albergo24a.html}
}

@article{albergo2025unifying,
  author  = {Michael Albergo and Nicholas M. Boffi and Eric Vanden-Eijnden},
  title   = {Stochastic Interpolants: A Unifying Framework for Flows and Diffusions},
  journal = {Journal of Machine Learning Research},
  year    = {2025},
  volume  = {26},
  number  = {209},
  pages   = {1--80},
  url     = {http://jmlr.org/papers/v26/23-1605.html}
}

@article{
boffi2025flowmapmatchingstochastic,
title={Flow map matching with stochastic interpolants: A mathematical framework for consistency models},
author={Nicholas Matthew Boffi and Michael Samuel Albergo and Eric Vanden-Eijnden},
journal={Transactions on Machine Learning Research},
issn={2835-8856},
year={2025},
urls={https://openreview.net/forum?id=cqDH0e6ak2},
note={}
}

@inproceedings{lipman2023flowmatching,
title={Flow Matching for Generative Modeling},
author={Yaron Lipman and Ricky T. Q. Chen and Heli Ben-Hamu and Maximilian Nickel and Matthew Le},
booktitle={The Eleventh International Conference on Learning Representations },
year={2023},
urls={https://openreview.net/forum?id=PqvMRDCJT9t}
}

@article{MieleLinde2026,
  title = {Diffusion Models for Multivariate Subsurface Generation and Efficient Probabilistic Inversion},
  author = {Miele, Roberto and Linde, Niklas},
  year = 2026,
  journal = {Computers \& Geosciences},
  volume = {207},
  pages = {106076},
  issn = {00983004},
  doi = {10.1016/j.cageo.2025.106076},
  urldate = {2025-12-05},
  langid = {english}
}

@misc{sabour2025testtime,
      title={Test-time scaling of diffusions with flow maps}, 
      author={Amirmojtaba Sabour and Michael S. Albergo and Carles Domingo-Enrich and Nicholas M. Boffi and Sanja Fidler and Karsten Kreis and Eric Vanden-Eijnden},
      year={2025},
      eprint={2511.22688},
      archivePrefix={arXiv},
      primaryClass={cs.LG},
      doi={https://arxiv.org/abs/2511.22688}, 
}

@inproceedings{song2021scorebased,
title={Score-based generative modeling through stochastic differential equations},
author={Yang Song and Jascha Sohl-Dickstein and Diederik P Kingma and Abhishek Kumar and Stefano Ermon and Ben Poole},
booktitle={International Conference on Learning Representations},
year={2021},
urls={https://openreview.net/forum?id=PxTIG12RRHS}
}

@inproceedings{Dhariwal2021diffusionmodels,
 author = {Dhariwal, Prafulla and Nichol, Alexander},
 booktitle = {Advances in Neural Information Processing Systems},
 editor = {M. Ranzato and A. Beygelzimer and Y. Dauphin and P. S. Liang and Wortman Vaughan, J.},
 pages = {8780--8794},
 publisher = {Curran Associates, Inc.},
 title = {Diffusion Models Beat {GANs} on Image Synthesis},
 urls= {https://proceedings.neurips.cc/paper_files/paper/2021/file/49ad23d1ec9fa4bd8d77d02681df5cfa-Paper.pdf},
 volume = {34},
 year = {2021}
}

@book{tarantola2005inverse,
  title     = {Inverse Problem Theory and Methods for Model Parameter Estimation},
  author    = {Tarantola, Albert},
  year      = {2005},
  publisher = {Society for Industrial and Applied Mathematics (SIAM)},
  address   = {Philadelphia, PA, USA},
  isbn      = {978-0-89871-572-9},
  doi       = {10.1137/1.9780898717921},
  url       = {https://epubs.siam.org/doi/book/10.1137/1.9780898717921}
}

@article{BAO2020125443,
title = {{Coupling ensemble smoother and deep learning with generative adversarial networks to deal with non-Gaussianity in flow and transport data assimilation}},
journal = {Journal of Hydrology},
volume = {590},
pages = {125443},
year = {2020},
issn = {0022-1694},
doi = {10.1016/j.jhydrol.2020.125443},
author = {Jichao Bao and Liangping Li and Fleford Redoloza},
}

@article{CANCHUMUNI201987,
title = {Towards a robust parameterization for conditioning facies models using deep variational autoencoders and ensemble smoother},
journal = {Computers \& Geosciences},
volume = {128},
pages = {87--102},
year = {2019},
issn = {0098-3004},
doi = {10.1016/j.cageo.2019.04.006},
author = {Canchumuni, Smith W. A. and Alexandre A. Emerick and Marco Aurélio C. Pacheco},
}

@inproceedings{chung2023diffusion,
  author       = {Hyungjin Chung and
                  Jeongsol Kim and
                  Michael Thompson McCann and
                  Marc Louis Klasky and
                  Jong Chul Ye},
  title        = {Diffusion Posterior Sampling for General Noisy Inverse Problems},
  booktitle    = {The Eleventh International Conference on Learning Representations,
                  {ICLR} 2023, Kigali, Rwanda, May 1-5, 2023},
  publisher    = {OpenReview.net},
  year         = {2023},
  urls={https://openreview.net/forum?id=OnD9zGAGT0k}
}

@article{DIFEDERICO2025105755,
title = {Latent diffusion models for parameterization of facies-based geomodels and their use in data assimilation},
journal = {Computers \& Geosciences},
volume = {194},
pages = {105755},
year = {2025},
issn = {0098-3004},
doi = {10.1016/j.cageo.2024.105755},
author = {Guido {Di Federico} and Louis J. Durlofsky},
}

@inproceedings{Goodfellow,
 author = {Goodfellow, Ian J. and Pouget-Abadie, Jean and Mirza, Mehdi and Xu, Bing and Warde-Farley, David and Ozair, Sherjil and Courville, Aaron and Bengio, Yoshua},
 booktitle = {Advances in Neural Information Processing Systems},
 editor = {Z. Ghahramani and M. Welling and C. Cortes and N. Lawrence and K. Q. Weinberger},
 publisher = {Curran Associates, Inc.},
 title = {Generative Adversarial Nets},
 volume = {27},
 pages={2672--2680},
 year = {2014}
}

@article{Ghyselincks,
author = {Ghyselincks, Simon and Okhmak, Valeriia and Zampini, Stefano and Turkiyyah, George and Keyes, David and Haber, Eldad},
title = {Synthetic Geology: Structural Geology Meets Deep Learning},
journal = {Journal of Geophysical Research: Machine Learning and Computation},
volume = {3},
number = {1},
pages = {e2025JH000986},
doi = {10.1029/2025JH000986},
urls= {https://agupubs.onlinelibrary.wiley.com/doi/abs/10.1029/2025JH000986},
year = {2026}
}

@inproceedings{
grathwohl2018ffjordfreeformcontinuousdynamics,
title={{FFJORD}: Free-form Continuous Dynamics for Scalable Reversible Generative Models},
author={Will Grathwohl and Ricky T. Q. Chen and Jesse Bettencourt and Ilya Sutskever and David Duvenaud},
booktitle={International Conference on Learning Representations},
year={2019},
urls={https://openreview.net/forum?id=rJxgknCcK7},
}

@inproceedings{ho2020denoisingdiffusionprobabilisticmodels,
  author       = {Jonathan Ho and
                  Ajay Jain and
                  Pieter Abbeel},
  editor       = {Hugo Larochelle and
                  Marc'Aurelio Ranzato and
                  Raia Hadsell and
                  Maria{-}Florina Balcan and
                  Hsuan{-}Tien Lin},
  title        = {Denoising Diffusion Probabilistic Models},
  booktitle    = {Advances in Neural Information Processing Systems},
  year         = {2020},
  volume={33},
  pages={6840--6851}
}

@inproceedings{Kingma_Welling,
  author       = {Diederik P. Kingma and
                  Max Welling},
  editor       = {Yoshua Bengio and
                  Yann LeCun},
  title        = {{Auto-encoding variational Bayes}},
  booktitle    = {2nd International Conference on Learning Representations, {ICLR} 2014,
                  Banff, AB, Canada, April 14-16, 2014, Conference Track Proceedings},
  year         = {2014},
  bibsource    = {dblp computer science bibliography, https://dblp.org},
  urls={https://mlanthology.org/iclr/2014/kingma2014iclr-auto/}
}

@article{LALOY2017387,
title = {Inversion using a new low-dimensional representation of complex binary geological media based on a deep neural network},
journal = {Advances in Water Resources},
volume = {110},
pages = {387--405},
year = {2017},
issn = {0309-1708},
doi = {10.1016/j.advwatres.2017.09.029},
author = {Eric Laloy and Romain Hérault and John Lee and Diederik Jacques and Niklas Linde},
}

@article{Laloy_etal_2018,
author = {Laloy, Eric and Hérault, Romain and Jacques, Diederik and Linde, Niklas},
title = {Training-Image Based Geostatistical Inversion Using a Spatial Generative Adversarial Neural Network},
journal = {Water Resources Research},
volume = {54},
number = {1},
pages = {381--406},
doi = {10.1002/2017WR022148},
year = {2018}
}

@article{LEE2025105750,
title = {Latent diffusion model for conditional reservoir facies generation},
journal = {{Computers \& Geosciences}},
volume = {194},
pages = {105750},
year = {2025},
issn = {0098-3004},
doi = {10.1016/j.cageo.2024.105750},
author = {Daesoo Lee and Oscar Ovanger and Jo Eidsvik and Erlend Aune and Jacob Skauvold and Ragnar Hauge}
}

@article{LEVY2023105263,
title = {Variational {Bayesian} inference with complex geostatistical priors using inverse autoregressive flows},
journal = {Computers \& Geosciences},
volume = {171},
pages = {105263},
year = {2023},
issn = {0098-3004},
doi = {10.1016/j.cageo.2022.105263},
author = {Shiran Levy and Eric Laloy and Niklas Linde},
}

@article{LINDE201586,
title = {Geological realism in hydrogeological and geophysical inverse modeling: A review},
journal = {Advances in Water Resources},
volume = {86},
pages = {86--101},
year = {2015},
issn = {0309-1708},
doi = {10.1016/j.advwatres.2015.09.019},
author = {Niklas Linde and Philippe Renard and Tapan Mukerji and Jef Caers},
}

@article{LINDE2017166,
title = {On uncertainty quantification in hydrogeology and hydrogeophysics},
journal = {Advances in Water Resources},
volume = {110},
pages = {166--181},
year = {2017},
issn = {0309-1708},
doi = {10.1016/j.advwatres.2017.10.014},
author = {Niklas Linde and David Ginsbourger and James Irving and Fabio Nobile and Arnaud Doucet},
}

@article{LOPEZALVIS2021104762,
title = {Deep generative models in inversion: The impact of the generator's nonlinearity and development of a new approach based on a variational autoencoder},
journal = {Computers \& Geosciences},
volume = {152},
pages = {104762},
year = {2021},
issn = {0098-3004},
doi = {10.1016/j.cageo.2021.104762},
author = {Jorge Lopez-Alvis and Eric Laloy and Frédéric Nguyen and Thomas Hermans},
}

@article{MIELE2024105622,
title = {Deep generative networks for multivariate fullstack seismic data inversion using inverse autoregressive flows},
journal = {Computers \& Geosciences},
volume = {188},
pages = {105622},
year = {2024},
issn = {0098-3004},
doi = {10.1016/j.cageo.2024.105622},
author = {Roberto Miele and Shiran Levy and Niklas Linde and Amilcar Soares and Leonardo Azevedo},
}

@Article{Mosser2020,
author={Mosser, Lukas
and Dubrule, Olivier
and Blunt, Martin J.},
title={Stochastic Seismic Waveform Inversion Using Generative Adversarial Networks as a Geological Prior},
journal={Mathematical Geosciences},
year={2020},
volume={52},
number={1},
pages={53--79},
issn={1874-8953},
doi={10.1007/s11004-019-09832-6},
}

@inproceedings{Mosser_2023,
  author    = {Mosser, L.},
  title     = {Deep Diffusion Models for Facies Modeling},
  booktitle = {84th EAGE Annual Conference \& Exhibition Workshop Programme},
  year      = {2023},
  pages     = {1--5},
  publisher = {European Association of Geoscientists \& Engineers},
  doi       = {10.3997/2214-4609.2023101627},
}

@Article{Ovanger2025,
author={Ovanger, Oscar
and Lee, Daesoo
and Eidsvik, Jo
and Hauge, Ragnar
and Skauvold, Jacob
and Aune, Erlend},
title={A Statistical Study of Latent Diffusion Models for Geological Facies Modeling},
journal={Mathematical Geosciences},
year={2025},
issn={1874-8953},
volume={57},
pages={1135--1159},
doi={10.1007/s11004-025-10178-5},
}

@InProceedings{sohldickstein2015deepunsupervisedlearningusing,
  title = 	 {Deep Unsupervised Learning using Nonequilibrium Thermodynamics},
  author = 	 {Sohl-Dickstein, Jascha and Weiss, Eric and Maheswaranathan, Niru and Ganguli, Surya},
  booktitle = 	 {Proceedings of the 32nd International Conference on Machine Learning},
  pages = 	 {2256--2265},
  year = 	 {2015},
  editor = 	 {Bach, Francis and Blei, David},
  volume = 	 {37},
  series = 	 {Proceedings of Machine Learning Research},
  address = 	 {Lille, France},
  publisher =    {PMLR},
  urls= 	 {https://proceedings.mlr.press/v37/sohl-dickstein15.html}
}

@article{Zhan_etal_2025,
author = {Zhan, Chuanjun and Dai, Zhenxue and Jiao, Jiu Jimmy and Soltanian, Mohamad Reza and Yin, Huichao and Carroll, Kenneth C.},
title = {Toward Artificial General Intelligence in Hydrogeological Modeling With an Integrated Latent Diffusion Framework},
journal = {Geophysical Research Letters},
volume = {52},
number = {3},
pages = {e2024GL114298},
doi = {10.1029/2024GL114298},
year = {2025}
}

@INPROCEEDINGS{kim2025flowdps,
  author={Kim, Jeongsol and Kim, Bryan Sangwoo and Ye, Jong Chul},
  booktitle={2025 IEEE/CVF International Conference on Computer Vision (ICCV)}, 
  title={{FlowDPS}: Flow-Driven Posterior Sampling for Inverse Problems}, 
  year={2025},
  volume={},
  number={},
  pages={12328--12337},
  doi={10.1109/ICCV51701.2025.01146}}

@ARTICLE{song2025flowmatchingposteriorsampling,
  author={Song, Kaiyu and Lai, Hanjiang and Pan, Yan and Yue, Kun and Yin, Jian},
  journal={IEEE Transactions on Image Processing}, 
  title={Flow-Matching Posterior Sampling: A Training-Free Conditional Generation for Flow Matching}, 
  year={2026},
  volume={35},
  number={},
  pages={5970--5981},
  doi={10.1109/TIP.2026.3698367}}

@ARTICLE{Wang2004,
  author={Wang, Zhou and Bovik, A. C. and Sheikh, H. R. and Simoncelli, E. P.},
  journal={IEEE Transactions on Image Processing}, 
  title={Image quality assessment: from error visibility to structural similarity}, 
  year={2004},
  volume={13},
  number={4},
  pages={600--612},
  doi={10.1109/TIP.2003.819861}}

@article{Good1952,
author = {Good, I. J.},
title = {Rational Decisions},
journal = {Journal of the Royal Statistical Society: Series B (Methodological)},
volume = {14},
number = {1},
pages = {107--114},
doi = {10.1111/j.2517-6161.1952.tb00104.x},
urls= {https://rss.onlinelibrary.wiley.com/doi/abs/10.1111/j.2517-6161.1952.tb00104.x},
year = {1952}
}

@ARTICLE{Lin11175213,
  author={Zhou, Lin and Gao, Jinghuai and Yang, Jihao and Chen, Hongling and Meng, Chuangji},
  journal={IEEE Transactions on Geoscience and Remote Sensing}, 
  title={{CA-DiffSeg}: Cross-Attention Guided Diffusion Model for Seismic Facies Segmentation}, 
  year={2026},
  volume={64},
  number={},
  pages={1--15},
  doi={10.1109/TGRS.2025.3612494}}

\end{document}